\pdfoutput=1
\documentclass[preprint,nopreprintline,11pt]{elsarticle}

\usepackage[utf8]{inputenc}
\usepackage[T1]{fontenc}
\usepackage{lmodern}
\usepackage[a4paper,margin=2.5cm]{geometry}
\usepackage{amsmath,amssymb,amsthm}
\usepackage{graphicx}
\usepackage[table]{xcolor}
\usepackage{booktabs,array}
\usepackage{enumitem}
\usepackage{algorithm}
\usepackage[noend]{algorithmic}
\usepackage{placeins}
\usepackage{flafter}
\usepackage{capt-of}

\newtheorem{proposition}{Proposition}
\newtheorem{lemma}[proposition]{Lemma}

\usepackage[hidelinks,
            pdftitle={Sobol--leverage collocation sets for the quasi-Newton phase of physics-informed neural network training},
            pdfauthor={Kevin von Bargen}]{hyperref}

\biboptions{sort&compress}

\input{t1lmr.fd}
\DeclareFontShape{T1}{lmr}{m}{scit}{<->ssub*lmr/m/scsl}{}

\newcolumntype{L}[1]{>{\raggedright\arraybackslash}p{#1}}

\newcommand{\sled}{\textsc{Sled}}
\newcommand{\cfg}[2]{\ensuremath{\text{\sled{}}\,(#1,\,#2)}} 
\newcommand{\Kout}{K_{\mathrm{out}}}
\newcommand{\Kfeat}{K_{\mathrm{feat}}}
\newcommand{\Nout}{N_{\mathrm{out}}}
\newcommand{\coh}{\mathrm{coh}}
\newcommand{\nfail}[1]{\kern2pt\textsuperscript{$\dagger$#1}} 

\begin{document}

\begin{frontmatter}
\title{Sobol--leverage collocation sets for the quasi-Newton phase of physics-informed neural network training}

\author{Kevin von Bargen\corref{cor1}}
\ead{kvonbargen@uni-osnabrueck.de}
\cortext[cor1]{Corresponding author.}
\affiliation{organization={Osnabr\"uck University},
             addressline={Joint Lab Artificial Intelligence and Data Science},
             city={Osnabr\"uck},
             country={Germany}}

\begin{abstract}
Physics-informed neural networks minimize a residual functional discretized at collocation points, and two-phase training pipelines continue pre-training with a quasi-Newton (QN) phase.
Existing pipelines keep the collocation set fixed without choosing it, or redraw it uniformly or by residual-based rules.
In this work, we propose the Sobol--leverage design (\sled{}), a domain-importance adaptation method for the QN phase that builds one collocation set from the pre-trained parameters and keeps it fixed.
Its points are scrambled Sobol points transported to a mixture of the uniform density and a normalized Christoffel function of the residual-Jacobian rows, weighted by the reciprocal of the mixture density.
On six benchmarks, we compare \sled{} with eight protocols implemented from the literature, from the same pre-trained parameters.
On every benchmark, its median error is within a factor of $1.10$ of the lowest median of these protocols, whereas each of them is at least a factor of $26$ above it on some benchmark.
The most robust published protocol has a median error above that of \sled{} by factors of 1.3 to 26 on every benchmark.
At a redraw, this protocol resets its inverse-Hessian approximation if it is not positive definite.
On the two benchmarks where this occurs, the reset raises its error on every seed, by a median paired factor of up to 5.6 compared with keeping the approximation.
Constructing the \sled{} set takes 5--10\,s, at most 0.5\,\% of the QN-phase time, and rebuilding it during the phase does not lower its error on any benchmark.
\end{abstract}

\end{frontmatter}

\section{Introduction}\label{sec:intro}
Physics-informed neural networks (PINNs) reformulate forward and inverse problems for partial differential equations (PDEs) as the minimization of a residual functional over the parameters of a neural surrogate~\citep{raissi2019pinn}.
The residual functional is discretized by a finite set of collocation points, at which the residual is evaluated.
Two-phase training, a pre-training phase with a stochastic optimizer followed by a quasi-Newton (QN) phase, is more accurate than single-phase training on a growing number of benchmarks~\citep{urban2025unveiling,kiyani2025optimizer,pinneval2026}.
The QN phase uses L-BFGS~\citep{rathore2024challenges}, L-BFGS in blocks alternating with Adam~\citep{wu2023comprehensive}, or the self-scaled Broyden method (SSBroyden)~\citep{urban2025unveiling,kiyani2025optimizer,toscano2026vrba,jnini2026curvature}.
The QN phase starts from the pre-trained parameters, those of the network at the end of pre-training.

During the QN phase, the optimizer minimizes a weighted mean of the squared residuals over $n$ points, the collocation set.
This weighted mean is a quadrature rule for the residual functional when each weight is the reciprocal of the sampling density of its point (Section~\ref{sec:quadrature}).
In the terminology of PINNeval~\citep{pinneval2026}, the collocation set and its point weights are chosen in the domain-importance adaptation component of a training pipeline.
In the QN phase, a pipeline makes two choices in this component and one in the optimizer; the literature has no common names for them.
The \emph{rule} says where the points and their weights come from.
The \emph{schedule} says whether the set is fixed for the whole phase or redrawn during it.
The \emph{memory rule} is the condition under which the inverse-Hessian approximation of the optimizer, its \emph{curvature memory}, is reset at a redraw.
We call one combination of a rule, a schedule and a memory rule a \emph{protocol}.

Domain-importance adaptation methods for PINNs fall into three classes.
The first class uses uniform or low-discrepancy points, which are used as training points for neural networks~\citep{mishra2021enhancing,longo2021higher}; for PINNs, \citet{wu2023comprehensive} compare Sobol points with other nonadaptive points, and \citet{matsubara2025number} use good lattice points.
The second class consists of residual-based methods, which choose the points, as in RAR~\citep{lu2021deepxde}, the residual-based adaptive distribution (RAD) and RAR-D~\citep{wu2023comprehensive}, R3~\citep{daw2023r3}, Langevin sampling~\citep{jeong2025mitigating}, residual importance sampling~\citep{nabian2021efficient}, DAS-PINNs~\citep{tang2023das}, failure-informed sampling~\citep{gao2023failure}, PACMANN~\citep{visser2025pacmann} and variational residual-based attention (vRBA)~\citep{toscano2026vrba}, or weight them, as in causal weighting~\citep{wang2024causality}, RBA~\citep{anagnostopoulos2024rba} and SA-PINN~\citep{mcclenny2023sapinn}.
All of these methods use the residual as a score; RAD, for example, draws its whole set from a density that increases with the residual.
PINNACLE~\citep{lau2024pinnacle}, CS4ML~\citep{adcock2023cs4ml} and Christoffel adaptive sampling (CAS4DL)~\citep{adcock2022cas4dl} form the third class, which selects points from network features.

The third class is related to optimal weighted least squares, which draws the points from a density proportional to the reciprocal of the classical Christoffel function of the approximation space, with the reciprocal density as weight~\citep{cohen2017optimal,hampton2015coherence,haberstich2022boosted}.
For kernel least squares, ridge-leverage sampling is the analogous design~\citep{alaoui2015fast,rudi2018fast}, and \citet{pauwels2018relating} relate the ridge leverage to regularized Christoffel functions.
For neural networks, CAS4DL samples from the Christoffel function of the last hidden features, recomputed during training.
CS4ML puts the differential operator into its Christoffel function for PINNs, but its PINN method and experiments sample from an operator-free surrogate.
\citet{gruhlke2024optimal} sample anew at every step from the Christoffel function of the tangent space for natural-gradient training.
None of these works builds one weighted collocation set from the pre-trained parameters and keeps it fixed for a QN phase.

Existing two-phase pipelines differ in all three choices (Table~\ref{tab:protocols}).
The set of the QN phase is either fixed, as a uniform random set~\citep{wu2023comprehensive,subramanian2022adaptive,rathore2024challenges}, a Latin hypercube set~\citep{raissi2019pinn} or the set inherited from pre-training in PINNeval~\citep{pinneval2026}, or redrawn, uniformly~\citep{urban2025unveiling,wang2025highprecision} or by a residual-based rule such as RAD~\citep{kiyani2025optimizer} or vRBA~\citep{toscano2026vrba}.
The memory rule is rarely stated, and the released codes reset the curvature memory if it is not positive definite~\citep{kiyani2025optimizer,toscano2026vrba,jnini2026curvature,wang2025highprecision}.
Two properties of the QN phase favor a fixed set and make its choice matter.
First, the curvature memory is built from gradient differences of one objective, which a redraw changes; \citet{visser2025pacmann} and \citet{wang2025highprecision} therefore warn against redraws in this phase, and the latter redraw only rarely.
Second, the QN phase minimizes the residual loss only on its collocation set, so the accuracy between the points depends on where they lie (Section~\ref{sec:quadrature}), and a poor fixed set is never replaced.

The studies closest to ours, by \citet{wu2023comprehensive}, \citet{florido2024guiding}, \citet{visser2025pacmann} and \citet{subramanian2022adaptive}, compare sampling rules carefully, each within its own pipeline with L-BFGS.
\citet{subramanian2022adaptive} also compare fixed sets with sets redrawn when the loss stalls.
PINNeval~\citep{pinneval2026} compares domain-importance adaptation methods in the pre-training of a competitive pipeline, not in its QN phase, by varying one component at a time.
However, none of these studies runs every rule from the same pre-trained parameters and varies the memory rule.

In this work, we propose the Sobol--leverage design (\sled{}), a domain-importance adaptation method for the QN phase that builds one weighted collocation set from the pre-trained parameters and keeps it fixed for the whole phase.
The density of this set is a defensive mixture~\citep{hesterberg1995weighted} of the uniform density, with the mixture weight~$\mu$, called the share, and a density proportional to a score.
The points are the first $n=2^m$ scrambled Sobol points transported to this density, with the reciprocal of the density as weights.
The recommended score of \sled{} is a leverage-type score of the residual-Jacobian rows at the pre-trained parameters: $\Kout$, the Christoffel function of their output-layer block.
The default share is $\max\{\rho,0\}$, where $\rho$ is the rank correlation of $\Kout$ with the squared norm of the full rows, the diagonal of their tangent kernel.
We write \cfg{g}{\mu} for the set with score $g$ and share $\mu$, recommend \cfg{\Kout}{\rho}, and use it as the reference of the studies of the construction.

Our first contribution is the construction of \sled{} and its motivation from importance sampling, leverage sampling and the stratification of scrambled Sobol points (Sections~\ref{sec:sled-score} and~\ref{sec:sled-rationale}).
Our second contribution is the comparison of protocols for the collocation set of the QN phase (Section~\ref{sec:rules}), from shared pre-trained parameters.
The comparison applies the approach of PINNeval to the QN phase, includes protocols implemented from the literature and covers six time-dependent benchmarks: the Burgers, Allen--Cahn (AC), Korteweg--de Vries (KdV), Kuramoto--Sivashinsky (KS) and Ginzburg--Landau (GL) equations and a Rayleigh--Taylor instability (RT).
A redraw study adds redrawn protocols with the curvature memory kept (Section~\ref{sec:res-redraw}).
Our third contribution is a study of the set size and the cost of \sled{} (Section~\ref{sec:res-size}) and an ablation study with other scores, fixed shares and changes of the construction (Section~\ref{sec:res-configs}).

The manuscript is organized as follows:
Section~\ref{sec:background} states the PDE problem and the collocation set as a quadrature rule, Section~\ref{sec:sled} presents \sled{}, Section~\ref{sec:setup} the benchmarks and the experimental setup, Section~\ref{sec:results} the results, and Section~\ref{sec:conclusion} the findings and the limitations.
The appendices give construction details (\ref{app:sled}), the statements and proofs (\ref{app:statements}), additional results (\ref{app:results}), the settings, reference solutions and statistics (\ref{app:setup}) and the settings of the protocols implemented from the literature (\ref{app:protocols}).

\section{Problem setting and two-phase training}\label{sec:background}

\subsection{The PDE problem and the residual functional}\label{sec:setting}

Let $\Omega=\prod_{a=0}^{d-1}[\underline{x}_a,\overline{x}_a]\subset\mathbb R^d$, with $\underline{x}_a<\overline{x}_a$, be a rectangular space-time domain with time as coordinate~$0$, and let $\nu$ denote the uniform probability measure on $\Omega$.
We denote by $\Omega_0=\{\underline{x}_0\}\times\prod_{a=1}^{d-1}[\underline{x}_a,\overline{x}_a]$ and $\Gamma=[\underline{x}_0,\overline{x}_0]\times\partial\bigl(\prod_{a=1}^{d-1}[\underline{x}_a,\overline{x}_a]\bigr)$.
Let $\mathcal N_1,\dots,\mathcal N_E$ be differential operators, $\mathcal I$ an initial operator and $\mathcal B$ a boundary operator. The PDE problem is to find a field $\boldsymbol u$ satisfying the governing equations, the initial condition and the boundary condition:
\begin{equation}
\mathcal N_e[\boldsymbol u]=0\ \text{in }\Omega,\quad e=1,\dots,E,\qquad
\mathcal I[\boldsymbol u]=0\ \text{on }\Omega_0,\qquad
\mathcal B[\boldsymbol u]=0\ \text{on }\Gamma.
\end{equation}
Here, $E=1$ for a scalar equation and $E>1$ for a system, the operators $\mathcal N_e$ may be nonlinear, and $\mathcal B$ may couple opposite faces of $\Gamma$, as a periodic condition does.

A network $\boldsymbol u_\theta$ with parameters $\theta\in\mathbb R^P$ approximates $\boldsymbol u$.
Let $\mathcal E=\{1,\dots,E,\mathrm{ic},\mathrm{bc}\}$ denote the set of equations of the problem: the governing equations, the initial condition and the boundary condition.
To each equation $e\in\mathcal E$, we associate a residual function $r_e(x;\theta)$ that measures the pointwise violation of $e$ by $\boldsymbol u_\theta$, e.g., $r_e(x;\theta)=\mathcal N_e[\boldsymbol u_\theta](x)$ for $e\le E$, and the set $D_e$ on which $e$ is enforced, i.e., $\Omega$, $\Omega_0$ or $\Gamma$.
Each equation is evaluated on a set $C_e\subset D_e$ with point weights $\omega(x)$, and its loss is
\begin{equation}\label{eq:loss-e}
\mathcal L_e(\theta)=\frac{1}{|C_e|}\sum_{x\in C_e}\omega(x)\,r_e(x;\theta)^2.
\end{equation}
With equation-level loss weights $\alpha_e>0$, the QN phase minimizes the composite loss
\begin{equation}\label{eq:qn-loss}
\mathcal L(\theta)=\sum_{e\in\mathcal E}\alpha_e\,\mathcal L_e(\theta).
\end{equation}

In this work, the governing equations share one collocation set $C=\{x_1,\dots,x_n\}\subset\Omega$ with point weights $\omega_i=\omega(x_i)$.
We refer to the part of Eq.~\eqref{eq:qn-loss} with the governing equations, $\sum_{e=1}^{E}\alpha_e\frac1n\sum_{i=1}^{n}\omega_i\,r_e(x_i;\theta)^2$, as the residual loss.

The weighted mean squared residual over $\Omega$,
\begin{equation}\label{eq:residual-functional}
\mathcal R(\theta)=\sum_{e=1}^{E}\alpha_e\int_{\Omega}r_e(x;\theta)^2\,\mathrm d\nu(x),
\end{equation}
is called the residual functional.
The activation functions of Table~\ref{tab:settings} are smooth, so $r_e(\cdot;\theta)$ is continuous on the compact $\Omega$ and $\mathcal R(\theta)$ is finite.
Since the collocation points lie in the space-time domain $\Omega$, the residual loss discretizes $\mathcal R$ over all of $\Omega$.

\subsection{Two-phase training and the quasi-Newton phase}\label{sec:two-phase}

During pre-training, Adam, SOAP~\citep{vyas2025soap} or another stochastic optimizer is run on collocation points usually redrawn at every iteration.
Pre-training ends with the pre-trained parameters $\theta_0$, and any adapted loss weights are fixed for the QN phase.
From $\theta_0$, the QN optimizer minimizes the loss of Eq.~\eqref{eq:qn-loss} on its collocation set with BFGS, L-BFGS, SSBroyden or another QN method.

A QN method keeps an approximation $H$ of the inverse Hessian of the loss, its curvature memory, and updates it from the differences of consecutive iterates and gradients.
At a redraw, the memory rule (Section~\ref{sec:intro}) keeps $H$, resets it to the identity $I$, or keeps $H$ if it passes a positive-definiteness test and resets it otherwise; we call the last rule the \emph{PD rule}.
The SSBroyden update is that of \citet{urban2025unveiling} and \citet{kiyani2025optimizer}, with the initial approximation $H_0=I$; the positive-definiteness test is in \ref{sec:ssbroyden}, and the sources of the memory rules in \ref{app:protocols}.

Natural-gradient and Gauss--Newton solvers, such as energy natural gradient descent~\citep{muller2023achieving} and ANaGRAM~\citep{schwencke2024anagram}, form a separate family of curvature-aware optimizers; the variants of \citet{dangel2024kfac} and \citet{guzmancordero2025improving} draw new collocation points at every iteration.
Our study fixes the QN optimizer to SSBroyden, the QN optimizer of PINNeval~\citep{pinneval2026} (Section~\ref{sec:setup-pipeline}; \ref{sec:ssbroyden}), and therefore does not include this family.

The functions $\varphi_e(x)=\sqrt{\alpha_e}\,\nabla_\theta r_e(x;\theta_0)$, $e=1,\dots,E$, $x\in\Omega$, are called the tangent features of the residual; at points $x_1,\dots,x_n\in\Omega$, the vectors $\varphi_e(x_i)^\top$ are the rows of the loss-weighted residual Jacobian at $\theta_0$.
The residual linearized at $\theta_0$ replaces each weighted residual $\sqrt{\alpha_e}\,r_e(x;\theta)$ by its first-order Taylor expansion $\sqrt{\alpha_e}\,r_e(x;\theta_0)+\varphi_e(x)^\top(\theta-\theta_0)$, which is affine in $\theta$ with gradient $\varphi_e(x)$.
For the linearized residual, minimizing the residual loss on the collocation set is a weighted linear least-squares problem in $\theta-\theta_0$ whose matrix has the $nE$ rows $\varphi_e(x_i)^\top$.

\subsection{The collocation set as a quadrature rule}\label{sec:quadrature}

A rule whose points follow a density $q>0$ on $\Omega$ with respect to $\nu$ can weight them by $\omega_i=1/q(x_i)$, the weights of importance sampling, which correct for $q$.
For points with density $q$ and these weights, the weighted mean $\frac1n\sum_{i=1}^{n}\omega_i\,r_e(x_i;\theta)^2$ is, for fixed $\theta$, an unbiased estimate of the mean $\int_{\Omega}r_e(x;\theta)^2\,\mathrm{d}\nu(x)$.
Summed over $e$ with the loss weights $\alpha_e$, the residual loss is therefore a quadrature rule for the residual functional $\mathcal{R}$ (Eq.~\eqref{eq:residual-functional}), with nodes $x_i$ and quadrature weights $\omega_i/n$.
Both $\mathcal{R}$ and this rule exclude the initial- and boundary-condition terms.
For uniform and scrambled Sobol points, $q\equiv1$ gives unit weights $\omega_i=1$.
For points with density $p\not\equiv1$, unit weights make the residual loss a quadrature rule for the $p$-weighted functional $\sum_{e=1}^{E}\alpha_e\int_{\Omega}r_e^2\,p\,\mathrm{d}\nu$, not for $\mathcal{R}$.
With unit weights, i.i.d.\ uniform points make the residual loss a Monte Carlo rule for $\mathcal R$, and low-discrepancy points, such as Sobol points~\citep{sobol1967distribution}, a quasi-Monte Carlo rule.

Defensive mixtures with the uniform density bound the importance weights~\citep{hesterberg1995weighted,owen2000safe}.
Let $v_1,\dots,v_N$ be an $L^2(\nu)$-orthonormal basis of a linear space $V$; for least squares in $V$, the leverage of $x\in\Omega$ is $K_V(x)=\sum_{j=1}^{N}v_j(x)^2$.
The optimal weighted least-squares method of \citet{cohen2017optimal} samples from $q=K_V/N$ with weights $1/q$.
As in \citet{adcock2022cas4dl} and \citet{adcock2023cs4ml}, $K_V$, the reciprocal of the classical Christoffel function, is called the Christoffel function.
In kernel ridge regression, ridge leverage scores replace the leverage~\citep{alaoui2015fast,musco2017recursive}.

\section{The Sobol--leverage design}\label{sec:sled}

\subsection{Definition}

\begin{figure}[tbp]
\centering
\includegraphics[width=\linewidth]{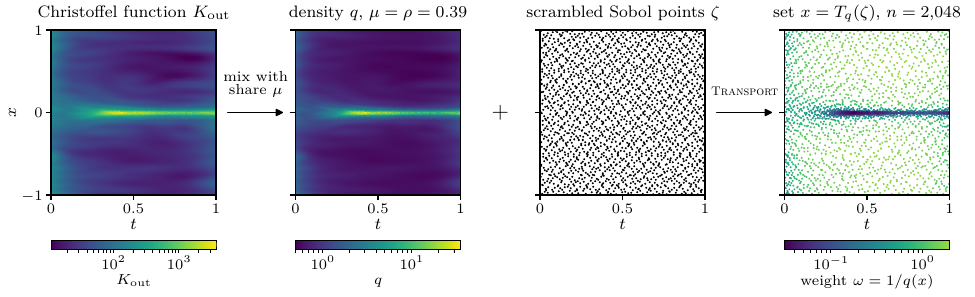}\par\smallskip
\includegraphics[width=\linewidth]{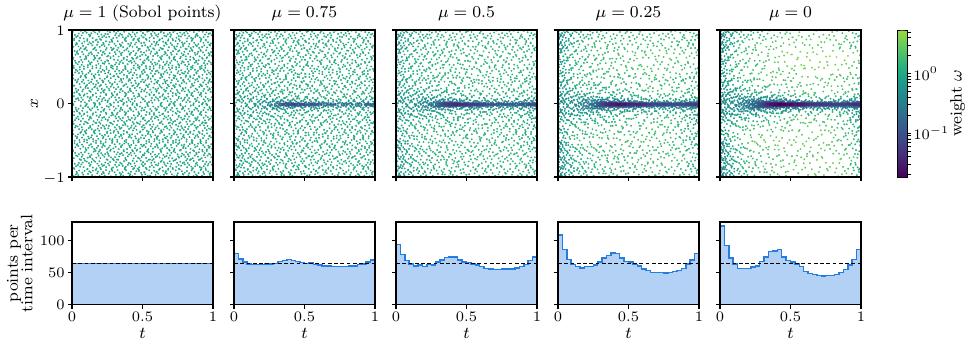}
\caption{Construction of a \sled{} set and the sets for five shares. Burgers, pre-trained parameters of one seed, score $\Kout$ (Section~\ref{sec:sled-score}), $n=2{,}048$ for legibility. Top, left to right: the score on the pool (log scale); the density $q$ at the default share 0.39 (log scale; Section~\ref{sec:sled-share}); scrambled Sobol points; transported Sobol points, colored by $\omega$. Bottom: the sets for the shares $\mu=1$ (the Sobol points), $0.75$, $0.5$, $0.25$ and $0$ (the score-only set), colored by $\omega$ on one log scale. Under each, points per time interval ($32$ equal-length intervals), with the uniform-set count $n/32$ as a line. The share is the mixture weight of the uniform density, not a share of points.}\label{fig:construction}
\end{figure}

\sled{} builds one weighted collocation set from $\theta_0$.
The density $q$ of the set is the mixture of the uniform density and a density proportional to a \emph{score} $g\ge 0$ with $0<\int_{\Omega}g\,\mathrm d\nu<\infty$,
\begin{equation}\label{eq:density}
q(x)=\mu+(1-\mu)\,\frac{g(x)}{\int_{\Omega}g\,\mathrm d\nu}.
\end{equation}
The \emph{share} $\mu\in[0,1]$ is the mixture weight of the uniform density.
The points $x_1,\dots,x_n$ are the first $n=2^m$ scrambled Sobol points $\zeta_1,\dots,\zeta_n$ transported to $q$ by the inverse Rosenblatt transform $\mathcal T_q$ (Section~\ref{sec:sled-transport}), with point weights $\omega_i$,
\begin{equation}\label{eq:transport}
x_i=\mathcal T_q(\zeta_i),\qquad \omega_i=\frac{1}{q(x_i)},\qquad i=1,\dots,n.
\end{equation}
We write \cfg{g}{\mu} for the set with score $g$ and share $\mu$.
The share $\mu=1$ gives the Sobol points with unit weights, and the set \cfg{g}{0} is called the score-only set.
Fig.~\ref{fig:construction} shows the construction and the sets for five shares on Burgers (Section~\ref{sec:benchmarks}), and Algorithm~\ref{alg:sled} states it step by step.

\subsection{Scores}\label{sec:sled-score}

Every score is evaluated on a stratified pool $z_1,\dots,z_M$ of points drawn uniformly in congruent cells of $\Omega$ (\ref{app:sled}); the collocation points are not selected from the pool.
The leverage-type scores defined below ($\Kout$, $\Kfeat$ and the estimate $\hat\ell$ of the ridge leverage) are normalized by the Gram matrix of their feature rows.

Let $\varphi_e$, $e=1,\dots,E$, be the tangent features of the residual (Section~\ref{sec:two-phase}), let $\lambda>0$ be a ridge level, and let $\mathbf G=\mathbb E_{x\sim\nu}\bigl[\sum_{e}\varphi_e(x)\varphi_e(x)^\top\bigr]$ be their second-moment matrix.
The residual block $\Theta\bigl((e,x),(e',y)\bigr)=\varphi_e(x)^\top\varphi_{e'}(y)$ of the neural tangent kernel of the PINN \citep{jacot2018ntk,wang2022when} is called the tangent kernel of the residual.
The ridge leverage of $x\in\Omega$ is
\begin{equation}\label{eq:leverage}
\ell_\lambda(x)=\sum_{e=1}^{E}\varphi_e(x)^\top(\mathbf G+\lambda I)^{-1}\varphi_e(x)
\end{equation}
\citep[see, e.g.,][]{alaoui2015fast,musco2017recursive}.
Since the loss of Eq.~\eqref{eq:qn-loss} has no ridge term, $\lambda$ is a constant of the score and not of the training problem.
The Nystr\"om estimate~\citep{musco2017recursive,rudi2018fast} $\hat\ell$ of $\ell_\lambda$ at the pool points, computed from a subset of the pool points as landmarks, is defined in \ref{app:nystrom}.

Let $\theta_{\mathrm{out}}$ denote the output-layer parameters. We define the output-layer features
\begin{equation}
\varphi_e^{\mathrm{out}}(x)=\sqrt{\alpha_e}\,\nabla_{\theta_{\mathrm{out}}}r_e(x;\theta_0),\qquad e=1,\dots,E,
\end{equation}
which are the rows of the output-layer block of the loss-weighted residual Jacobian at $\theta_0$.
Their Christoffel function on the pool, in the convention of Section~\ref{sec:quadrature}, is
\begin{equation}\label{eq:kout}
  \Kout(x)=\sum_{e=1}^{E}\varphi_e^{\mathrm{out}}(x)^\top\mathbf G_{\mathrm{out}}^{+}\varphi_e^{\mathrm{out}}(x),
  \qquad
  \mathbf G_{\mathrm{out}}=\frac{1}{M}\sum_{j=1}^{M}\sum_{e=1}^{E}\varphi_e^{\mathrm{out}}(z_j)\,\varphi_e^{\mathrm{out}}(z_j)^\top,
\end{equation}
with $\mathbf G_{\mathrm{out}}^{+}$ the pseudoinverse of $\mathbf G_{\mathrm{out}}$.
At a pool point $z_j$, $\Kout(z_j)/M$ is the sum over $e$ of the statistical leverages \citep{drineas2012fast,ma2015statistical} of the rows $\varphi_e^{\mathrm{out}}(z_j)^\top$ in the matrix of these rows over the pool, and $\Kout$ needs no ridge level and no landmarks (\ref{app:sled}).
The score $\Kout$ is the Gauss--Newton-linearized analog, with the differential operator kept, of the Christoffel function that \citet{adcock2023cs4ml} define for PINN operators.

Let $\mathbf h(x)$ be the last hidden features at $\theta_0$, with the constant function added if the output layer has a bias.
Their Christoffel function, computed in the same way as $\Kout$, is $\Kfeat(x)=\mathbf h(x)^\top\mathbf G_{\mathrm{feat}}^{+}\mathbf h(x)$, where $\mathbf G_{\mathrm{feat}}^{+}$ is the pseudoinverse of the pool second-moment matrix $\mathbf G_{\mathrm{feat}}$.
The Christoffel function $\Kfeat$ is the score of CAS4DL~\citep{adcock2022cas4dl} and the operator-free surrogate of the Christoffel function in CS4ML~\citep{adcock2023cs4ml}.
Unlike $\Kout$, $\Kfeat$ depends on neither the differential operator nor the loss weights: it is the leverage of fitting the solution with the last hidden features, not of the residual rows that the QN phase fits.

Let $\kappa$ denote the diagonal of the tangent kernel of the residual, summed over the residuals,
\begin{equation}\label{eq:kappa}
\kappa(x)=\sum_{e=1}^{E}\|\varphi_e(x)\|_2^2,
\end{equation}
i.e., the squared norm of the residual-Jacobian rows at $x$; we refer to $\kappa$ as the kernel diagonal (its relation to $\Kout$ through the ridge leverage: Lemma~\ref{lem:christoffel}).
The density of RAD~\citep{wu2023comprehensive} is built on the residual magnitude $\lvert r\rvert(x)=\bigl(\sum_{e=1}^{E}\alpha_e\,r_e(x;\theta_0)^2\bigr)^{1/2}$ at $\theta_0$.

\subsection{Density, transport and weights}\label{sec:sled-transport}

We discretize the density of Eq.~\eqref{eq:density} on the pool by the cell values $Q_c=\mu+(1-\mu)\,g_c/\mathrm{mean}(g)$ (line~6 of Algorithm~\ref{alg:sled}).

\begin{algorithm}[t]
\caption{\cfg{g}{\mu}: the fixed collocation set of the QN phase}
\label{alg:sled}
\begin{algorithmic}[1]
\REQUIRE pre-trained parameters $\theta_0$; loss weights $\alpha_1,\dots,\alpha_E$ of the $E$ residuals; domain $\Omega=\prod_{a=0}^{d-1}[\underline{x}_a,\overline{x}_a]$ with time as coordinate $0$ (Section~\ref{sec:setting}); set size $n=2^m$; seed $s$; score $g\ge0$ on the pool, $g\not\equiv0$ (Section~\ref{sec:sled-score}); share $\mu\in[0,1]$ or ``$\rho$'' (with $g=\Kout$; Section~\ref{sec:sled-share})
\ENSURE points $x_1,\dots,x_n\in\Omega$ and weights $\omega_1,\dots,\omega_n$
\STATE $M\gets4n$; cut $\Omega$ into $M$ congruent cells by halving the axes, time first; pool $z_1,\dots,z_M$: one uniform point in each cell
\STATE \algorithmicif\ $g=\hat\ell$ \algorithmicthen\ $\hat\ell(z_j)$, $j\le M$ $\gets$ \textsc{Nystr\"omLeverage}$(\theta_0,\alpha,z)$ \hfill (Algorithm~\ref{alg:nystrom})
\STATE score $g_j\gets g(z_j)$ for $j\le M$, with $g$ one of $\Kout$ (Eq.~\eqref{eq:kout}), $\Kfeat$ (both by singular value decomposition on the pool; \ref{app:sled}), $\hat\ell$ (line~2), $\kappa$ (as in line~\ref{line:sled-share}) or $\lvert r\rvert$ \hfill (Section~\ref{sec:sled-score})
\IF{the share is ``$\rho$''}\label{line:sled-rho}
\STATE\label{line:sled-share} $\kappa(z_j)$, $j\le M$ $\gets$ \textsc{KernelDiagonal}$(\theta_0,\alpha,z)$ (Eq.~\eqref{eq:kappa}; Algorithm~\ref{alg:nystrom}); \ $\rho\gets$ Spearman rank correlation of $\Kout$ and $\kappa$ over the pool; \ $\mu\gets\max\{\rho,0\}$
\ENDIF
\STATE cell values $Q_c\gets\mu+(1-\mu)\,g_{j(c)}\big/\bigl(\tfrac1M\sum_{j=1}^M g_j\bigr)$ for every cell $c$, with $z_{j(c)}$ its pool point
\STATE\label{line:sled-sobol} $\zeta_1,\dots,\zeta_n\gets$ the first $n=2^m$ scrambled Sobol points in $[0,1)^d$ for seed $s$, a $(t,m,d)$-net
\FOR{$i=1,\dots,n$}
\STATE\label{line:sled-transport} $(y_i,q_i)\gets$ \textsc{Transport}$(Q,\zeta_i)$ \hfill (Algorithm~\ref{alg:transport})
\STATE $x_i\gets\underline{x}+y_i\odot(\overline{x}-\underline{x})$, with $\underline{x}=(\underline{x}_a)_a$, $\overline{x}=(\overline{x}_a)_a$; \ $\omega_i\gets1/q_i$
\ENDFOR
\RETURN $(x_i,\omega_i)_{i=1}^n$
\end{algorithmic}
\end{algorithm}

Here, $g_c$ is the score at the pool point of cell $c$ (line~3), and $\mathrm{mean}(g)=\frac1M\sum_{j=1}^{M}g_j$ replaces $\int_{\Omega}g\,\mathrm d\nu$.
In the following, $q$ denotes the continuous interpolated density that equals $Q_c$ at the center of cell $c$ and interpolates multilinearly between cell centers (\ref{app:sled}).
The inverse Rosenblatt transform $\mathcal T_q$ and the point weights $\omega_i$ in Eq.~\eqref{eq:transport} use this $q$.
Since the cell values have the mean $1$ and the interpolation keeps this mean, $\int_{\Omega}q\,\mathrm d\nu=1$.

The points $\zeta_1,\dots,\zeta_n\in[0,1)^d$ in Eq.~\eqref{eq:transport} are the first $n=2^m$ scrambled Sobol points for the seed $s$ (line~\ref{line:sled-sobol} of Algorithm~\ref{alg:sled}), the same points as in the protocol Sobol (Section~\ref{sec:rules}) for this seed.
Scrambling makes each $\zeta_i$ uniformly distributed on $[0,1)^d$~\citep{owen1995randomly,matousek1998l2}.
We transport them to $q$, regarded as a density on $[0,1)^d$ through the affine map onto $\Omega$, by the inverse Rosenblatt transform \citep{rosenblatt1952remarks}, coordinate by coordinate and starting with time (line~\ref{line:sled-transport}).
Let $F_0$ be the distribution function of the time marginal of $q$, and, for $a=1,\dots,d-1$, let $F_a(\,\cdot\mid y_0,\dots,y_{a-1})$ be that of the conditional density of coordinate $a$ given $y_0,\dots,y_{a-1}$.
For $\zeta=(\zeta^{(0)},\dots,\zeta^{(d-1)})\in[0,1)^d$, the inverse Rosenblatt transform is defined by
\begin{equation}\label{eq:rosenblatt}
y_0=F_0^{-1}(\zeta^{(0)}),\qquad y_a=F_a^{-1}(\zeta^{(a)}\mid y_0,\dots,y_{a-1}),\quad a=1,\dots,d-1,
\end{equation}
and $\mathcal T_q(\zeta)$ is the image of $y=(y_0,\dots,y_{d-1})$ under this affine map.
The inversion in closed form and the density $q(x)$ returned with each point $x=\mathcal T_q(\zeta)$ are in Algorithm~\ref{alg:transport} of \ref{app:sled}.

If $\zeta$ is uniform on $[0,1)^d$, then $\mathcal T_q(\zeta)$ has density $q$ \citep[see, e.g.,][]{rosenblatt1952remarks}.
Let $f$ be $\nu$-integrable.
For $\mu>0$, $q$ is positive on $\Omega$, and $\int_{[0,1)^d}(f/q)\circ\mathcal T_q\,\mathrm d\zeta=\int_{\Omega}f\,\mathrm d\nu$.
Since $\omega_i\,f(x_i)=\bigl((f/q)\circ\mathcal T_q\bigr)(\zeta_i)$, the weighted mean of $f$ is the quasi-Monte Carlo rule for this integral,
\begin{equation}\label{eq:estimate}
\frac1n\sum_{i=1}^{n}\omega_i\,f(x_i)=\frac1n\sum_{i=1}^{n}\Bigl(\frac{f}{q}\circ\mathcal T_q\Bigr)(\zeta_i)\approx\int_{\Omega}f\,\mathrm d\nu .
\end{equation}
With $f=r_e^2$, Eq.~\eqref{eq:estimate} is a randomized quasi-Monte Carlo version of the quadrature rule of Section~\ref{sec:quadrature}.

\subsection{Weights, uniform part and point set}\label{sec:sled-rationale}

In leverage and Christoffel sampling for weighted least squares with i.i.d.\ points in a fixed linear space, the sufficient numbers of points grow with the supremum of the ratio of the least-squares Christoffel function to the density~$q$ \citep{cohen2017optimal,hampton2015coherence}.
Let a score $g$ in place of the Christoffel function have the mean $\bar g$ and the coherence $\coh(g)=\operatorname{ess\,sup} g/\bar g$.
For the density $q$ of Eq.~\eqref{eq:density} with $0<\mu<1$, the essential supremum of $g/q$ over $\Omega$ is then $\coh(g)\,\bar g/(\mu+(1-\mu)\,\coh(g))$ (Lemma~\ref{lem:mixture} of \ref{app:statements}).
It is nondecreasing in the share $\mu$, from $\bar g$ as $\mu\to0$ to $\coh(g)\,\bar g$, its value for the uniform density.
The coherence $\coh(g)$ is large when $g$ is concentrated, as $\Kout$ is along the shock layer of Burgers (Fig.~\ref{fig:construction}; Table~\ref{tab:app-diag}).
This statement concerns the idealized density of Eq.~\eqref{eq:density}, not the interpolated density of Section~\ref{sec:sled-transport}.

By Section~\ref{sec:quadrature}, the point weights $\omega_i=1/q(x_i)$ keep the residual loss a quadrature rule for $\mathcal R$ for points with any positive density $q$.
Since this property needs only that the points follow $q$, two choices are separate: the density, which determines where the points lie, and the point set drawn from it.
However, a score that is small where the squared residual is large places few points there with large weights $1/q$, which raises the variance of the quadrature rule.
As Proposition~\ref{prop:noharm} states, the uniform part of the mixture bounds this increase for every score.

\begin{proposition}[Defensive bounds]\label{prop:noharm}
Let $0<\mu\le1$ and let $g\ge0$ be the score.
For the density of Eq.~\eqref{eq:density}, let $g$ have a positive mean over $\Omega$; for the interpolated density of Section~\ref{sec:sled-transport}, let $g$ have a positive mean over the pool.
Let $q$ denote either density.
Then the following holds.
\begin{enumerate}[label=(\roman*)]
\item $q\ge\mu$ on $\Omega$; for the interpolated density, every point weight of the set of Algorithm~\ref{alg:sled} satisfies $\omega_i\le1/\mu$.
\item\emergencystretch=2em $\int_{\Omega}(f/q)^2\,q\,\mathrm d\nu\le\mu^{-1}\int_{\Omega}f^2\,\mathrm d\nu$ for every square-integrable $f$ on $\Omega$, and, for $\mu<1$, $\int_{\Omega}(f/q)^2\,q\,\mathrm d\nu\le(1-\mu)^{-1}\int_{\Omega}(f/p_g)^2\,p_g\,\mathrm d\nu$, where $p_g=(q-\mu)/(1-\mu)$ is the density of the score alone.
\item For the interpolated density, every closed subinterval of $[\underline{x}_0,\overline{x}_0]$ of length at least $2(\overline{x}_0-\underline{x}_0)/(\mu n)$ contains the time of a point of the set of Algorithm~\ref{alg:sled}.
\end{enumerate}
\end{proposition}

Parts~(i) and~(ii) are the bounds of a defensive mixture in importance sampling \citep{hesterberg1995weighted,owen2000safe}; they state no gain over the better of the two parts of the mixture and do not determine the share.
Part~(iii) bounds only the gaps in time, not those in space.
Proposition~\ref{prop:noharm} needs $\mu>0$; its proof and the cases in which its bounds are attained are in \ref{app:statements}.

For the point set, \sled{} uses all of the first $n=2^m$ scrambled Sobol points.
Since the scramble is independent of $q$ (\ref{app:sled}) and $\mathcal T_q$ maps the uniform distribution to $q$, every point $x_i$ has, given $q$, density $q$.
For a $\nu$-integrable $f$ that does not depend on the set, the weighted mean of Eq.~\eqref{eq:estimate} is therefore, given $q$, an unbiased estimate of $\int_{\Omega}f\,\mathrm d\nu$.
For $\mu>0$ and a square-integrable $f$, the integrand $(f/q)\circ\mathcal T_q$ is square-integrable on $[0,1)^d$ by Proposition~\ref{prop:noharm}(ii).
For a fixed $q$ and the scramble of \ref{app:sled}, whose variance equals that of nested uniform scrambling \citep{owen2003variance}, the variance of the estimate is then $o(1/n)$ as $m\to\infty$ \citep{owen1997monte}.
Since $(f/q)\circ\mathcal T_q$ is only piecewise smooth even for a smooth $f$, no faster rate is claimed.
For $n$ i.i.d.\ draws from $q$, the estimate has the variance $\sigma_q^2/n$ instead, where $\sigma_q^2$ is the variance of $f/q$ under $q$.

\subsection{The share}\label{sec:sled-share}

The share $\mu$ is either fixed or set by the default rule (lines~\ref{line:sled-rho} and~\ref{line:sled-share} of Algorithm~\ref{alg:sled}),
\begin{equation}\label{eq:share}
\mu=\max\{\rho,0\},\qquad \rho=\operatorname{Spearman}\bigl(\Kout,\kappa\bigr)\ \text{over the pool},
\end{equation}
where $\operatorname{Spearman}(\cdot,\cdot)$ denotes the Spearman rank correlation and $\kappa$ is the kernel diagonal of Eq.~\eqref{eq:kappa}, computed exactly at every pool point from the parameter gradients of its $E$ residual rows (\ref{app:sled}; an estimate from random probes: \ref{app:sled-probes}).
Throughout, \emph{the share $\rho$} denotes the share $\max\{\rho,0\}$ of Eq.~\eqref{eq:share}.

The default rule is not derived and has no tuned constant, and the rank correlation depends only on the order of the pool values of $\Kout$ and $\kappa$, not on their scale; \ref{app:sled-diag} explains its values below~$1$.
For $\rho\le0$, the default share is $0$ and the set is the score-only set \cfg{\Kout}{0}, to which Proposition~\ref{prop:noharm} does not apply; the seeds on which this occurs are listed in \ref{app:sled-diag}.
A fixed share $\mu>0$ excludes this case and needs no kernel diagonal.

We recommend the configuration \cfg{\Kout}{\rho}.
Its score is the leverage of the residual rows that the QN phase fits, restricted to the output layer, with the differential operator and the loss weights kept (Section~\ref{sec:sled-score}).
Both its score and its share are computed exactly on the pool, without a ridge level, landmarks or random probes.
The evidence for this recommendation is in Section~\ref{sec:results}: the main comparison (Section~\ref{sec:res-protocols}) and the ablation study (Section~\ref{sec:res-configs}), in which no fixed share has a lower error than the share $\rho$ on any benchmark.

\subsection{Properties}\label{sec:sled-properties}

Let $(x_i,\omega_i)_{i=1}^{n}$ be the set returned by Algorithm~\ref{alg:sled} for a share $\mu\in[0,1]$.
The following properties hold by construction.
\begin{enumerate}[label=(\roman*)]
\item All $n=2^m$ points of the net are transported; the net is never truncated~\citep{owen2022dropping}.
\item The set consists of $n$ distinct points, not selected from the pool.
\item Coordinate~$0$ of the Sobol points is a scrambled van der Corput sequence, whose first $2^m$ points form a $(0,m,1)$-net~\citep{dick2010digital,matousek1998l2} and lie one in each interval $[j/n,(j+1)/n)$.
Since the time of $x_i$ is $F_0^{-1}$ at coordinate~$0$ of $\zeta_i$, the times of the set lie one in each interval $[F_0^{-1}(j/n),F_0^{-1}((j+1)/n))$, each of mass $1/n$ under the time marginal of $q$.
\item The set is a deterministic function of $\theta_0$, the loss weights $\alpha_e$ and the seed $s$.
\end{enumerate}

Proposition~\ref{prop:noharm} and Lemma~\ref{lem:christoffel} concern the collocation set and the residual linearized at~$\theta_0$.
The quadrature, unbiasedness and variance statements concern integrands that do not depend on the set.

\section{Numerical examples and experimental setup}\label{sec:setup}
\subsection{Benchmark problems}\label{sec:benchmarks}
\begin{figure}[tbp]
\centering
\includegraphics[width=\linewidth]{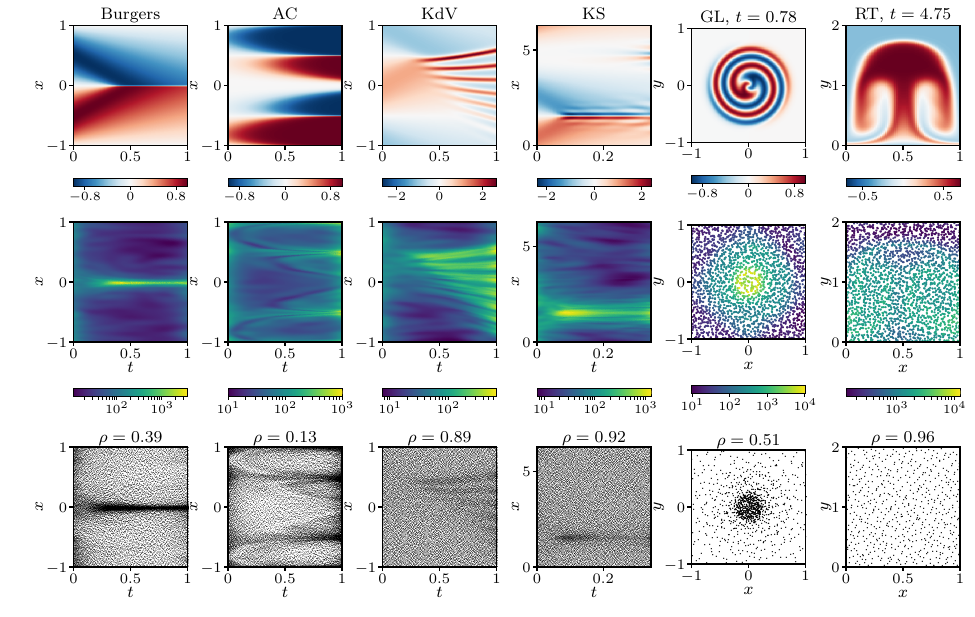}
\caption{Benchmark problems: reference solutions and, at the pre-trained parameters of one seed, the score $\Kout$ and \cfg{\Kout}{\rho} sets. One column per benchmark. Rows: the reference solution (GL: the real part $u$ of $A$, RT: $T$, each at the time in the panel title); the score $\Kout$ on the pool (log scale); the \cfg{\Kout}{\rho} set at $n=16{,}384$, with the share $\rho$ of the seed in the panel title.
GL and RT, rows 2 and 3: the pool points and the points of the set near the time of row 1, projected to $(x,y)$.}\label{fig:gallery}
\end{figure}

We consider six benchmarks (Fig.~\ref{fig:gallery}): the Burgers, Allen--Cahn (AC), Korteweg--de Vries (KdV) and Kuramoto--Sivashinsky (KS) equations in one space dimension, and the Ginzburg--Landau (GL) and Rayleigh--Taylor (RT) systems in two.
Every benchmark is a forward problem.
We report the error of $u$ on Burgers, AC, KdV and KS, of the real part $u$ of $A$ on GL and of the temperature $T$ on RT.

\paragraph{Burgers equation}
The viscous Burgers equation with the viscosity $\varepsilon$ reads
\begin{equation}\label{eq:burgers}
\begin{gathered}
u_t + uu_x - \varepsilon u_{xx} = 0,\qquad (t,x)\in[0,1]\times[-1,1],\\
u(0,x) = -\sin(\pi x),\qquad \varepsilon=1/(100\pi).
\end{gathered}
\end{equation}

\paragraph{Allen--Cahn equation}
We use the variant of \citet{kiyani2025optimizer},
\begin{equation}\label{eq:ac}
u_t - 10^{-4}u_{xx} + 5u^3 - 5u = 0,\quad (t,x)\in[0,1]\times[-1,1],\quad u(0,x) = x^2\sin(2\pi x).
\end{equation}

\paragraph{Korteweg--de Vries equation}
The KdV equation reads
\begin{equation}\label{eq:kdv}
u_t + uu_x + \delta^2u_{xxx} = 0,\enspace (t,x)\in[0,1]\times[-1,1],\enspace u(0,x) = \cos(\pi x),\enspace \delta=0.022,
\end{equation}
with the dispersion coefficient $\delta^2$ of \citet{zabusky1965interaction}.

\paragraph{Kuramoto--Sivashinsky equation}
The KS equation is solved in the form
\begin{equation}\label{eq:ks}
\begin{gathered}
u_t + \tfrac{100}{16}\,uu_x + \tfrac{100}{16^2}\,u_{xx} + \tfrac{100}{16^4}\,u_{xxxx} = 0,\qquad (t,x)\in[0,t_{\mathrm{end}}]\times[0,2\pi],\\
u(0,x) = \cos(x)\bigl(1+\sin(x)\bigr),\qquad t_{\mathrm{end}}=0.344.
\end{gathered}
\end{equation}

\paragraph{Ginzburg--Landau equation}
The GL equation for the complex amplitude $A$ reads
\begin{equation}\label{eq:gl}
\begin{gathered}
A_t - 0.004\,\Delta A - 10A + (10+15i)\,A|A|^2 = 0,\quad (t,x,y)\in[0,t_{\mathrm{end}}]\times[-1,1]^2,\\
A(0,x,y) = (10y+10ix)\exp\!\bigl(-25(x^2+y^2)\bigr),\qquad t_{\mathrm{end}}=0.79.
\end{gathered}
\end{equation}
The equation is integrated as the real system for $A=u+iv$.

\paragraph{Rayleigh--Taylor problem}
The RT problem is a thermal Boussinesq configuration of Rayleigh--Taylor type,
\begin{equation}\label{eq:rt}
\begin{gathered}
\boldsymbol u_t + (\boldsymbol u\cdot\nabla)\boldsymbol u = -\nabla p + \sqrt{\mathrm{Pr}/\mathrm{Ra}}\,\Delta \boldsymbol u + T\boldsymbol e_y,\\
\nabla\cdot\boldsymbol u = 0,\qquad T_t + (\boldsymbol u\cdot\nabla) T = (\mathrm{Pr}\,\mathrm{Ra})^{-1/2}\,\Delta T,\\
(t,x,y)\in[0,t_{\mathrm{end}}]\times[0,1]\times[0,2],\quad t_{\mathrm{end}}=4.75,\quad \mathrm{Pr}=0.71,\quad \mathrm{Ra}=10^6,\\
(\boldsymbol u,T)(0,x,y)=(\boldsymbol u,T)_{\mathrm{ref}}(1.01,x,y),
\end{gathered}
\end{equation}
with the velocity $\boldsymbol u=(u,v)$, the pressure $p$, the temperature $T$, the unit vector $\boldsymbol e_y$, the Prandtl number $\mathrm{Pr}$, the Rayleigh number $\mathrm{Ra}$ and the reference trajectory $(\cdot)_{\mathrm{ref}}$ of Table~\ref{tab:references}.
On the two walls $y\in\{0,2\}$, the wall condition is $u=v=T=0$, evaluated on both walls at the time and horizontal coordinate of each interior collocation point with unit weights.

\paragraph{Reference solutions}
The reference solutions are computed with spectral solvers; Table~\ref{tab:references} gives the solvers, their resolutions and the self-convergence of each reference.
On KdV, KS and GL, the reference data are those of \citet{wang2026pseudo}; on KS and GL, the realized horizon ends at the last stored time of these data within the time range of that study (\ref{app:references}).

\subsection{Training pipeline and error measure}\label{sec:setup-pipeline}
The network is a multilayer perceptron (MLP) with five hidden layers of width 64, applied to random Fourier features of the input~\citep{rahimi2007random,tancik2020fourier}.
In pre-training, the SOAP optimizer~\citep{vyas2025soap} runs for 2{,}000 iterations (20{,}000 on GL and RT) on 8{,}192 points that are redrawn at every iteration.
During pre-training, the loss weights $\alpha_e$ are set from the gradient norms of the loss terms as in \citet{wang2023expert}.
In the QN phase, SSBroyden runs in float64 for at most 40{,}000 iterations on a collocation set of $n=16{,}384$ points, unless another $n$ is stated.
These fixed components of the pipeline are those of the best results of PINNeval~\citep{pinneval2026}, so every component not under evaluation is instantiated competitively.
The remaining settings are in \ref{app:settings}.

For each benchmark, we report the relative $L^2$ error of the field named in Section~\ref{sec:benchmarks} with respect to its spectral reference solution, on the grid of the reference over the realized horizon.
Let $u^{\mathrm f}_\theta$ and $u^{\mathrm f}_{\mathrm{ref}}$ denote this field of the network with parameters $\theta$ and of the reference solution, respectively, and let $x^{\mathrm{ref}}_1,\dots,x^{\mathrm{ref}}_{N_{\mathrm{ref}}}$ denote the points of this grid.
The relative $L^2$ error is
\begin{equation}\label{eq:relerr}
\mathrm{err}(\theta)=\frac{\|u^{\mathrm f}_\theta-u^{\mathrm f}_{\mathrm{ref}}\|_{\mathrm{ref}}}{\|u^{\mathrm f}_{\mathrm{ref}}\|_{\mathrm{ref}}},\qquad \|v\|_{\mathrm{ref}}=\Bigl(\sum_{j=1}^{N_{\mathrm{ref}}}v(x^{\mathrm{ref}}_j)^2\Bigr)^{1/2}.
\end{equation}
A seed of one protocol or configuration on one benchmark is said to \emph{fail to train} if its error is above a tenth of the error of the pre-trained network (Table~\ref{tab:settings}).

\subsection{Collocation protocols compared}\label{sec:rules}
The eleven protocols of Table~\ref{tab:study-protocols}, run at $n=16{,}384$, form the main comparison (Section~\ref{sec:res-protocols}); its EvalCard, in the format of PINNeval~\citep{pinneval2026}, is in \ref{app:evalcard}.

\begin{table}[tbp]
\caption{Collocation protocols of the main comparison, $n=16{,}384$. Memory rule at a redraw: reset if not positive definite (PD); --: no redraw.}
\label{tab:study-protocols}
\centering
\footnotesize
\setlength{\tabcolsep}{3pt}
\begin{tabular}{@{}l>{\raggedright\arraybackslash}p{0.29\linewidth}ll>{\raggedright\arraybackslash}p{0.2\linewidth}@{}}
\toprule
\textbf{Protocol} & \textbf{Rule} & \textbf{Schedule} & \textbf{\begin{tabular}[b]{@{}l@{}}Memory\\rule\end{tabular}} & \textbf{Class} \\
\midrule
Sobol & scrambled Sobol points & fixed & -- & published protocol \citep{wu2023comprehensive} \\
Uniform & i.i.d.\ uniform & fixed & -- & published protocol \citep{wu2023comprehensive} \\
RAD & RAD \citep{wu2023comprehensive} & fixed & -- & published rule, ours \\
PINNACLE-K & PINNACLE, $k$-means++ \citep{lau2024pinnacle} & fixed & -- & published rule, ours \\
PINNACLE-S & PINNACLE, sampling \citep{lau2024pinnacle} & fixed & -- & published rule, ours \\
\addlinespace[2pt]
Uniform-500-PD & i.i.d.\ uniform & every 500 & PD & published protocol \citep{urban2025unveiling} \\
RAD-500-PD & RAD & every 500 & PD & published protocol \citep{kiyani2025optimizer} \\
vRBA-100-PD & vRBA, fixed candidate points & every 100 & PD & published protocol \citep{toscano2026vrba} \\
\addlinespace[2pt]
\cfg{\Kout}{\rho} & Algorithm~\ref{alg:sled} & fixed & -- & ours \\
\cfg{\Kout}{0.75} & Algorithm~\ref{alg:sled} & fixed & -- & ours \\
\cfg{\Kfeat}{0.75} & Algorithm~\ref{alg:sled} & fixed & -- & ours \\
\bottomrule
\end{tabular}
\end{table}

A \emph{published protocol} takes its rule, its schedule and, where stated, its memory rule from a source.
The published protocols are the fixed uniform set and the fixed Sobol points of the QN phase of \citet{wu2023comprehensive}, and the \emph{refresh protocols}, which redraw the set with the period of their source.
The refresh protocols use the PD rule, as the released codes of \citet{kiyani2025optimizer} and \citet{toscano2026vrba} do; \citet{urban2025unveiling} do not state a memory rule.
A rule of a source whose set we build after pre-training and keep fixed (RAD, PINNACLE-K and PINNACLE-S) is called a \emph{published rule, ours}: no source runs it as a protocol of the QN phase.
These two classes form the eight \emph{protocols implemented from the literature}.
The redraw study of Section~\ref{sec:res-redraw} adds redraws with the memory kept, which are ours and named without the suffix PD, e.g., RAD-500 (Table~\ref{tab:redraw}).
It also rebuilds the set of \cfg{\Kout}{\rho} at the current parameters every 500 QN iterations, with the memory kept or with the PD rule, or, with the memory kept, draws a new scramble every 500 iterations and rebuilds the set every 10{,}000 iterations.
Every protocol runs in our pipeline, with SSBroyden and at $n=16{,}384$, so ``published'' covers what a protocol takes from its source, not the numbers reported there.
The settings of the protocols implemented from the literature are in \ref{app:protocols}.

The ablation study runs the further configurations of \sled{} in Table~\ref{tab:configs}, grouped into three blocks.
Block~A replaces the score $\Kout$ at a fixed share by $\hat\ell$, $\Kfeat$, $\kappa$ or $\lvert r\rvert$ (Section~\ref{sec:sled-score}), with \cfg{\Kout}{\mu} at the same share as the reference.
Block~B runs the score $\Kout$ at the fixed shares $1$ (the set of Sobol), 0.75, 0.5, 0.25 and~$0$, with \cfg{\Kout}{\rho} as the reference.
Block~C replaces, in \cfg{\Kout}{\rho} and \cfg{\Kout}{0.5}, the Sobol points by $n$ i.i.d.\ uniform points (line~7 of Algorithm~\ref{alg:sled}), which gives $n$ i.i.d.\ draws from $q$, or the weights $1/q$ by unit weights (line~10). Block~C also contains \cfg{\Kout}{\rho} with an independent scramble, as a control for the scramble alone.

\subsection{Seeds, statistics and hardware}\label{sec:setup-stats}
The main comparison and the redraw study run every protocol of Tables~\ref{tab:study-protocols} and~\ref{tab:redraw} on ten seeds, except the rebuilt sets of \cfg{\Kout}{\rho}.
These rebuilt sets, the set-size study and the ablation study use the first six of them, except the rows of Table~\ref{tab:configs} that belong to the main comparison, which use all ten.
We report the median error over the seeds, and all runs of a seed start from the same pre-trained parameters.
Run times are measured on one NVIDIA A100 GPU with 80\,GB of VRAM.

\section{Results}\label{sec:results}

\subsection{Main comparison}\label{sec:res-protocols}
Table~\ref{tab:main-results} shows the median error over ten seeds of the eleven protocols on the six benchmarks at $n=16{,}384$.
On every benchmark, the median error of the recommended configuration \cfg{\Kout}{\rho} is within a factor of 1.10 of the lowest median of the eight protocols implemented from the literature (Section~\ref{sec:rules}), whereas that of each of these protocols is at least a factor of 26 above that of \cfg{\Kout}{\rho} on at least one benchmark.
With the fixed share 0.75 in place of $\rho$, which needs no kernel diagonal, the median error of \cfg{\Kout}{0.75} is within a factor of 1.55 of the lowest median of these protocols on every benchmark, and each of them is at least a factor of 28 above it on at least one benchmark.
Compared with the fixed share 0.75, the share $\rho$ therefore lowers the largest factor to the lowest median from 1.55 to 1.10, both on KS.
Of the five published protocols, RAD-500-PD is the most robust: it is the only one whose median error is within a factor of 5.8 of their lowest median on every benchmark.
Compared with RAD-500-PD, the median error of \cfg{\Kout}{\rho} is lower by factors of 1.3 to 26 on every benchmark.
Compared with the fixed Sobol points, the set that \sled{} transports, the median error of \cfg{\Kout}{\rho} is lower by a factor of 172 on Burgers, 4.9 on AC and 45 on GL.
Every protocol of the main comparison is paired with \cfg{\Kout}{\rho} seed by seed in Table~\ref{tab:app-ratios}.

\begin{table}[tbp]
\centering
\caption{Relative $L^2$ error of the main comparison. Median over ten seeds, $n=16{,}384$.
Last row: the median share $\max\{\rho,0\}$ of \cfg{\Kout}{\rho} over the seeds. Bold: the lowest median of a column and every median of the column within a factor of 1.3 of it, except medians with a failed seed. {} $^{\dagger k}$: $k$ seeds failed to train (Section~\ref{sec:setup-pipeline}).}
\label{tab:main-results}
\small
\resizebox{\linewidth}{!}{\begin{tabular}{@{}l*{6}{c}@{}}
\toprule
& \multicolumn{6}{c}{\textbf{Relative $L^2$ error, median over the seeds}}\\
\cmidrule(l){2-7}
\textbf{Protocol} & Burgers & AC & KdV & KS & GL & RT\\
\midrule
\multicolumn{7}{@{}l}{\emph{Fixed set}}\\
\cfg{\Kout}{\rho} & $\mathbf{1.39\times10^{-10}}$ & $\mathbf{9.93\times10^{-8}}$ & $\mathbf{6.57\times10^{-7}}$ & $\mathbf{2.26\times10^{-7}}$ & $\mathbf{3.26\times10^{-5}}$ & $\mathbf{4.44\times10^{-4}}$\\
\cfg{\Kout}{0.75} & $\mathbf{1.32\times10^{-10}}$ & $\mathbf{1.16\times10^{-7}}$ & $\mathbf{5.98\times10^{-7}}$ & $3.20\times10^{-7}$ & $\mathbf{3.17\times10^{-5}}$ & $\mathbf{5.61\times10^{-4}}$\\
\cfg{\Kfeat}{0.75} & $\mathbf{1.41\times10^{-10}}$ & $\mathbf{1.12\times10^{-7}}$ & $\mathbf{5.76\times10^{-7}}$ & $\mathbf{2.01\times10^{-7}}$ & $\mathbf{3.01\times10^{-5}}$ & $\mathbf{5.65\times10^{-4}}$\\
Sobol & $2.39\times10^{-8}$ & $4.84\times10^{-7}$ & $\mathbf{6.58\times10^{-7}}$ & $\mathbf{2.06\times10^{-7}}$ & $1.48\times10^{-3}$ & $\mathbf{4.52\times10^{-4}}$\\
Uniform & $1.34\times10^{-7}$ & $9.92\times10^{-7}$ & $\mathbf{6.71\times10^{-7}}$ & $1.32\times10^{-6}$ & $3.03\times10^{-3}$ & $\mathbf{4.94\times10^{-4}}$\\
RAD & $4.94\times10^{-10}$ & $9.21\times10^{-7}$ & $7.68\times10^{-7}$ & $1.45\times10^{-5}$\nfail{4} & $6.45\times10^{-5}$ & $1.50\times10^{-2}$\nfail{5}\\
PINNACLE-K & $4.19\times10^{-10}$ & $\mathbf{1.10\times10^{-7}}$ & $2.77\times10^{-3}$ & $1.18\times10^{-1}$\nfail{10} & $3.59\times10^{-4}$ & $4.66\times10^{-1}$\nfail{10}\\
PINNACLE-S & $4.14\times10^{-8}$ & $4.81\times10^{-4}$\nfail{4} & $2.38\times10^{-2}$\nfail{2} & $1.34\times10^{-1}$\nfail{10} & $1.19\times10^{-4}$ & $4.71\times10^{-1}$\nfail{10}\\
\multicolumn{7}{@{}l}{\emph{Redrawn, memory reset if not PD (published refresh protocols)}}\\
Uniform-500-PD & $3.94\times10^{-8}$ & $2.77\times10^{-7}$ & $1.16\times10^{-6}$ & $1.70\times10^{-6}$ & $3.06\times10^{-4}$ & $1.15\times10^{-3}$\\
RAD-500-PD & $3.65\times10^{-9}$ & $1.33\times10^{-7}$ & $1.06\times10^{-6}$ & $1.19\times10^{-6}$ & $1.35\times10^{-4}$ & $1.83\times10^{-3}$\\
vRBA-100-PD & $6.78\times10^{-9}$ & $1.66\times10^{-7}$ & $1.18\times10^{-6}$ & $2.46\times10^{-6}$ & $4.29\times10^{-4}$ & $2.76\times10^{-3}$\\
\midrule
\footnotesize\itshape median share $\max\{\rho,0\}$ & \footnotesize$0.37$ & \footnotesize$0.13$ & \footnotesize$0.87$ & \footnotesize$0.94$ & \footnotesize$0.37$ & \footnotesize$0.97$\\
\bottomrule
\end{tabular}
}
\end{table}

On Burgers, AC and GL, \cfg{\Kout}{\rho} has a lower error than every protocol implemented from the literature on at least nine of the ten seeds, by a median paired factor of more than 1.3 except against the fixed PINNACLE-K set on AC (Table~\ref{tab:app-ratios}).

On KdV, KS and RT, where the set of \cfg{\Kout}{\rho} is close to the Sobol points, the fixed Sobol points have the lowest median of the protocols implemented from the literature, and their error is within a factor of~2 of that of \cfg{\Kout}{\rho}.

On KS and RT, each of the three fixed rules implemented from the literature that score the residual or its tangent features, i.e., RAD, PINNACLE-K and PINNACLE-S, fails to train on some or all of the seeds; their sets on Burgers and KS are shown in \ref{app:res-sets}.
PINNACLE-S also fails to train on some of the seeds on AC and KdV.

\begin{figure}[!tb]
\centering
\includegraphics{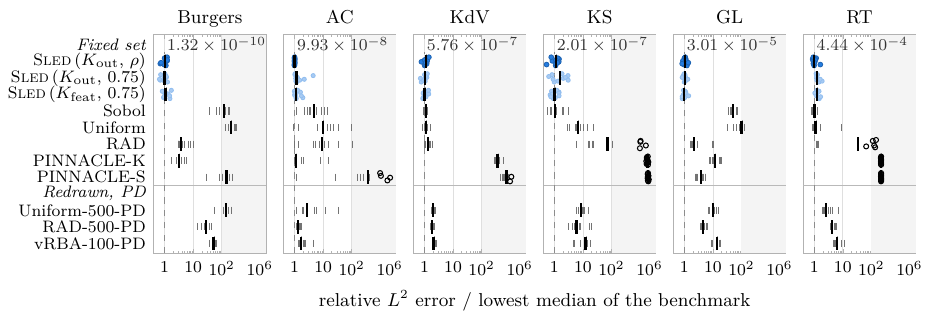}
\caption{Relative $L^2$ error of each of the ten seeds ($n=16{,}384$) divided by the lowest median of its benchmark in Table~\ref{tab:main-results} (dashed line, with the value of that median at its top).
Columns, rows and blocks as in Table~\ref{tab:main-results}. Dots: \cfg{\Kout}{\rho} dark, \cfg{\Kout}{0.75} and \cfg{\Kfeat}{0.75} light.
Ticks: the seeds of the protocols implemented from the literature; open circles: seeds that failed to train. Bars: medians. Shaded: compressed scale above $10^{2}$.}
\label{fig:perseed}
\end{figure}

Fig.~\ref{fig:perseed} shows the error of every seed; no seed of \cfg{\Kout}{\rho} fails to train. The pointwise error and the error during the QN phase are shown in \ref{app:res-gl}.

\subsection{Set size and cost}\label{sec:res-size}
\begin{figure}[!tb]
\centering
\includegraphics[width=\linewidth]{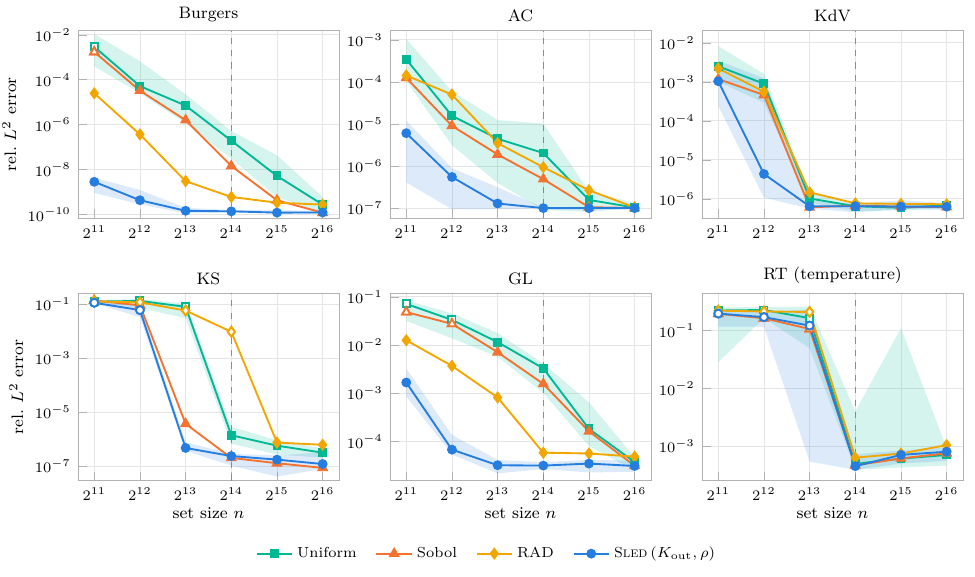}
\caption{Error against the set size. Median relative $L^2$ error over six seeds against $n$ for Uniform, Sobol, RAD and \cfg{\Kout}{\rho}; the bands are the range over the seeds for Uniform and \cfg{\Kout}{\rho}; the dashed line marks $n=16{,}384$. Open markers: at least half of the seeds failed. Values in Table~\ref{tab:app-size}.}
\label{fig:size}
\end{figure}

Fig.~\ref{fig:size} shows the median error over six seeds of the fixed uniform set, the Sobol points, RAD and \cfg{\Kout}{\rho} against the set size, from $n=2{,}048$ to $n=65{,}536$.

With $n=2{,}048$ on Burgers and GL and $n=4{,}096$ on AC, \cfg{\Kout}{\rho} reaches the error that the fixed uniform set of the same study reaches with $n=16{,}384$, a set larger by a factor of 8 on Burgers and GL and of 4 on AC.
The fixed Sobol points need a set larger by a factor of 4 on Burgers, 2 on AC and 4 on GL to come within a factor of 1.3 of the median of \cfg{\Kout}{\rho} at $n=16{,}384$.
At these sizes, a QN iteration on the Sobol points is longer by factors of 1.4 to 2.2 than on the set of \cfg{\Kout}{\rho} at $n=16{,}384$ (Table~\ref{tab:app-runtime-n}).

From $n=16{,}384$ to $n=65{,}536$, the error of \cfg{\Kout}{\rho} changes by less than a factor of 1.3 on Burgers, AC, KdV and GL.
In contrast, on Burgers, AC and GL, the errors of the fixed uniform set and of the Sobol points decrease by more than this factor.
At $n=65{,}536$, the medians of the Sobol points and of \cfg{\Kout}{\rho} are within a factor of 1.3 of each other on every benchmark except KS, where that of the Sobol points is lower by a factor of 1.4.
On RT, the errors of the fixed uniform set, the Sobol points and \cfg{\Kout}{\rho} rise over this range.
At $n=2{,}048$ and $n=4{,}096$, every fixed set of Fig.~\ref{fig:size} fails to train on every seed on KS and RT.

At $n=16{,}384$, constructing the set of \cfg{\Kout}{\rho} takes 5--10\,s, and constructing that of \cfg{\Kout}{0.75}, which needs no kernel diagonal, takes 1--9\,s.
These times are at most 0.5\,\% of the QN-phase time.
The operation counts of the construction are in \ref{app:sled}.

\subsection{Ablation study}\label{sec:res-configs}
Table~\ref{tab:configs} pairs each configuration seed by seed with the reference of its block.

\begin{table}[!h]
\centering
\scriptsize
\caption{Ablation study, configurations of \sled{}: median over the seeds of the ratio of the error to that of the reference run with the same seed; seeds with a lower error than the reference; $\downarrow$ ($\uparrow$): upper (lower) middle ratio at most $1/1.3$ (at least $1.3$; \ref{app:stats}) and a lower (higher) error on at least nine of ten or on all six seeds, with no more failed seeds for $\downarrow$; two or more additional failed seeds also give $\uparrow$; ($k$~failed): $k$ seeds of the configuration failed to train; ($k$ and $k'$~failed): $k$ seeds of the configuration and $k'$ of the reference.}
\label{tab:configs}
\resizebox{\linewidth}{!}{\begin{tabular}{@{}lcccccc@{}}
\toprule
Configuration & Burgers & AC & KdV & KS & GL & RT\\
\midrule
\multicolumn{7}{@{}l}{\emph{A.\ Score in place of $\Kout$ at a fixed share $\mu$; reference: \cfg{\Kout}{\mu} with the same share $\mu$}}\\
\cfg{\hat\ell}{0} & 1.86 1/6 & 1.00 4/6 & 0.92 4/6 & $3\times10^{4}$$\uparrow$ 0/6 (4~failed) & 2.51$\uparrow$ 0/6 & 480$\uparrow$ 0/6 (6 and 2~failed)\\
\cfg{\hat\ell}{0.25} & 1.27 1/6 & 1.02 1/6 & 0.95 3/6 & 1.93 1/6 & 1.03 3/6 & 130$\uparrow$ 1/6 (3~failed)\\
\cfg{\hat\ell}{0.5} & 1.29 0/6 & 1.04 1/6 & 0.91 4/6 & 1.43 1/6 & 1.06 3/6 & 1.03 3/6 (1~failed)\\
\cfg{\hat\ell}{0.75} & 1.10 3/6 & 0.98 3/6 & 1.13 2/6 & 0.98 3/6 & 0.96 4/6 & 1.02 3/6\\
\cfg{\Kfeat}{0.5} & 0.98 4/6 & 1.00 3/6 & 1.05 3/6 & 0.50 5/6 & 1.03 3/6 & 0.90 3/6\\
\cfg{\Kfeat}{0.75} & 1.15 3/10 & 0.91 8/10 & 1.09 4/10 & 0.73 8/10 & 0.97 6/10 & 1.01 5/10\\
\cfg{\kappa}{0.5} & 1.38$\uparrow$ 0/6 & 22$\uparrow$ 0/6 & 1.00 3/6 & 2.81$\uparrow$ 0/6 & 4.80$\uparrow$ 0/6 & 1.00 4/6 (1~failed)\\
\cfg{\lvert r\rvert}{0.5} & 1.80$\uparrow$ 0/6 & 6.87$\uparrow$ 0/6 & 1.09 3/6 & 2.62 1/6 & 1.72 2/6 & 0.82 6/6\\
\addlinespace
\multicolumn{7}{@{}l}{\emph{B.\ Fixed share in place of $\rho$, score $\Kout$; reference: \cfg{\Kout}{\rho}}}\\
\cfg{\Kout}{1} (the Sobol points) & 150$\uparrow$ 0/10 & 4.90$\uparrow$ 0/10 & 0.97 6/10 & 1.00 5/10 & 47$\uparrow$ 0/10 & 1.00 5/10\\
\cfg{\Kout}{0.75} & 0.94 6/10 & 1.17 0/10 & 0.92 9/10 & 1.75 4/10 & 0.96 7/10 & 1.28 0/10\\
\cfg{\Kout}{0.5} & 0.89 5/6 & 1.01 2/6 & 0.95 3/6 & 1.37 3/6 & 0.96 3/6 & 1.55$\uparrow$ 0/6\\
\cfg{\Kout}{0.25} & 1.01 2/6 & 1.00 3/6 & 1.00 3/6 & 2.02$\uparrow$ 0/6 & 1.01 3/6 & 1.87$\uparrow$ 0/6\\
\cfg{\Kout}{0} & 0.88 4/6 & 1.00 4/6 & 1.14 0/6 & 5.98$\uparrow$ 0/6 & 1.20 0/6 & 2.44$\uparrow$ 0/6 (2~failed)\\
\addlinespace
\multicolumn{7}{@{}l}{\emph{C.\ Point set, weights or scramble changed; reference: the same configuration, built by Algorithm~\ref{alg:sled} with the scramble of the seed}}\\
\cfg{\Kout}{\rho}, i.i.d.\ draws from $q$ & 1.74 1/6 & 1.05 1/6 & 0.93 4/6 & 6.63$\uparrow$ 0/6 & 1.19 2/6 & 1.19 2/6 (1~failed)\\
\cfg{\Kout}{\rho}, unit weights & 2.81$\uparrow$ 0/6 & 1.02 2/6 & 1.10 1/6 & 0.93 3/6 & 2.57$\uparrow$ 0/6 & 0.92 4/6\\
\cfg{\Kout}{0.5}, i.i.d.\ draws from $q$ & 1.31 0/6 & 1.02 3/6 & 1.02 2/6 & 3.90$\uparrow$ 0/6 & 1.03 3/6 & 3.45$\uparrow$ 1/6 (2~failed)\\
\cfg{\Kout}{0.5}, unit weights & 2.74$\uparrow$ 0/6 & 1.00 3/6 & 1.37$\uparrow$ 0/6 & 1.53 2/6 & 1.99$\uparrow$ 0/6 & 3.05$\uparrow$ 0/6 (1~failed)\\
\cfg{\Kout}{\rho}, independent scramble & 0.99 3/6 & 1.01 2/6 & 1.01 3/6 & 1.05 3/6 & 1.17 1/6 & 1.08 2/6 (1~failed)\\
\bottomrule
\end{tabular}}
\end{table}

In block A, the Nystr\"om estimate $\hat\ell$ has a higher error at the share $0$ on KS, GL and RT and at the share 0.25 on RT; it also fails to train on more seeds than $\Kout$ on KS at the share $0$ and on RT at both shares.
At the shares 0.5 and 0.75, $\hat\ell$ has a higher error on no benchmark; at the share 0.5, it has one more failed seed on RT.
The score $\Kfeat$ stays within a factor of~2 of $\Kout$ at the shares 0.5 and 0.75 on every benchmark except KS, where the seeds do not resolve the difference.
At the share 0.5, the kernel diagonal $\kappa$ as score has a higher error on Burgers, AC, KS and GL and one more failed seed on RT, and the residual magnitude $\lvert r\rvert$ has a higher error on Burgers and AC.
Since the density of RAD is that of \cfg{\lvert r\rvert}{0.5} (\ref{app:protocols}), the fixed RAD set differs from this set only in the draw of its points and in its unit weights.

In block B, the row of the share $1$ pairs the Sobol points of Section~\ref{sec:res-protocols} with \cfg{\Kout}{\rho} seed by seed; its median paired ratios differ from the ratios of the medians given there.
The share 0.75 has a higher error on no benchmark; on AC and RT, its error is above that of the share $\rho$ on all ten seeds, but by a median factor below 1.3.
On KS, however, the median error of \cfg{\Kout}{0.75} is outside the factor 1.3 of that of the Sobol points.
The share 0.5 has a higher error on RT, and the shares 0.25 and $0$ on KS and RT; the score-only set fails to train on RT on two of the six seeds.
Each fixed share except 0.75 therefore has a higher error than the share $\rho$ on at least one benchmark.
KS and RT, on which the shares 0.25 and $0$ have a higher error, are the two benchmarks with the largest median share $\rho$ (Table~\ref{tab:main-results}); the data are consistent with a high share where $\rho$ is high.
Fig.~\ref{fig:share-sens} shows the first six seeds of every share of $\Kout$.

In block C at the share $\rho$, i.i.d.\ draws from $q$ in place of the Sobol points have a higher error on KS and one more failed seed on RT, and unit weights in place of the weights $1/q$ have a higher error on Burgers and GL.
With an independent scramble, the error of \cfg{\Kout}{\rho} stays within a factor of~2 on Burgers, AC, KdV and GL, so the scramble alone does not explain the higher errors of unit weights; on RT, the independent scramble gives one more failed seed, as i.i.d.\ draws do.
At the share 0.5, i.i.d.\ draws have a higher error on KS and RT, with failed seeds on RT, and unit weights on Burgers, KdV, GL and RT, with one more failed seed on RT.

\subsection{Redrawing and the memory rule}\label{sec:res-redraw}
Table~\ref{tab:redraw} gives the redrawn protocols of the main comparison and of the redraw study next to the fixed sets of their rules.

\begin{table}[!h]
\centering
\caption{Redraw study: relative $L^2$ error of the redrawn protocols and of the fixed sets of their rules. Median over ten seeds (rebuilt sets of \cfg{\Kout}{\rho}: the first six), $n=16{,}384$; memory rule at a redraw: PD rule or kept; every 500/10{,}000: a new scramble every 500 and a rebuild at the current parameters every 10{,}000 QN iterations. $^{\dagger k}$: $k$ seeds failed to train.}
\label{tab:redraw}
\small
\resizebox{\linewidth}{!}{\begin{tabular}{@{}lll*{6}{c}@{}}
\toprule
\textbf{Rule} & \textbf{Schedule} & \textbf{Memory rule} & Burgers & AC & KdV & KS & GL & RT\\
\midrule
Uniform & fixed & -- & $1.34\times10^{-7}$ & $9.92\times10^{-7}$ & $6.71\times10^{-7}$ & $1.32\times10^{-6}$ & $3.03\times10^{-3}$ & $4.94\times10^{-4}$\\
 & every 500 & PD & $3.94\times10^{-8}$ & $2.77\times10^{-7}$ & $1.16\times10^{-6}$ & $1.70\times10^{-6}$ & $3.06\times10^{-4}$ & $1.15\times10^{-3}$\\
 & every 500 & kept & $2.52\times10^{-8}$ & $3.06\times10^{-7}$ & $1.16\times10^{-6}$ & $1.70\times10^{-6}$ & $3.06\times10^{-4}$ & $1.15\times10^{-3}$\\
\midrule
Sobol & fixed & -- & $2.39\times10^{-8}$ & $4.84\times10^{-7}$ & $6.58\times10^{-7}$ & $2.06\times10^{-7}$ & $1.48\times10^{-3}$ & $4.52\times10^{-4}$\\
 & every 500 & kept & $4.67\times10^{-9}$ & $2.03\times10^{-7}$ & $8.09\times10^{-7}$ & $3.62\times10^{-7}$ & $3.38\times10^{-4}$ & $1.22\times10^{-3}$\\
\midrule
RAD & fixed & -- & $4.94\times10^{-10}$ & $9.21\times10^{-7}$ & $7.68\times10^{-7}$ & $1.45\times10^{-5}$\nfail{4} & $6.45\times10^{-5}$ & $1.50\times10^{-2}$\nfail{5}\\
 & every 500 & PD & $3.65\times10^{-9}$ & $1.33\times10^{-7}$ & $1.06\times10^{-6}$ & $1.19\times10^{-6}$ & $1.35\times10^{-4}$ & $1.83\times10^{-3}$\\
 & every 500 & kept & $6.53\times10^{-10}$ & $1.06\times10^{-7}$ & $1.06\times10^{-6}$ & $1.19\times10^{-6}$ & $1.35\times10^{-4}$ & $1.83\times10^{-3}$\\
\midrule
vRBA & every 100 & PD & $6.78\times10^{-9}$ & $1.66\times10^{-7}$ & $1.18\times10^{-6}$ & $2.46\times10^{-6}$ & $4.29\times10^{-4}$ & $2.76\times10^{-3}$\\
 & every 100 & kept & $1.66\times10^{-9}$ & $1.24\times10^{-7}$ & $1.18\times10^{-6}$ & $2.46\times10^{-6}$ & $4.29\times10^{-4}$ & $2.76\times10^{-3}$\\
\midrule
PINNACLE-K & fixed & -- & $4.19\times10^{-10}$ & $1.10\times10^{-7}$ & $2.77\times10^{-3}$ & $1.18\times10^{-1}$\nfail{10} & $3.59\times10^{-4}$ & $4.66\times10^{-1}$\nfail{10}\\
 & every 500 & kept & $4.78\times10^{-10}$ & $1.08\times10^{-7}$ & $1.74\times10^{-6}$ & $1.18\times10^{-5}$ & $3.34\times10^{-4}$ & $1.47\times10^{-2}$\nfail{3}\\
\midrule
\cfg{\Kout}{\rho} & fixed & -- & $1.39\times10^{-10}$ & $9.93\times10^{-8}$ & $6.57\times10^{-7}$ & $2.26\times10^{-7}$ & $3.26\times10^{-5}$ & $4.44\times10^{-4}$\\
 & every 500 & PD & $8.44\times10^{-10}$ & $1.10\times10^{-7}$ & $8.07\times10^{-7}$ & $3.33\times10^{-7}$ & $4.93\times10^{-5}$ & $1.12\times10^{-3}$\\
 & every 500 & kept & $1.42\times10^{-10}$ & $9.93\times10^{-8}$ & $8.07\times10^{-7}$ & $3.33\times10^{-7}$ & $4.93\times10^{-5}$ & $1.12\times10^{-3}$\\
 & every 500/10{,}000 & kept & $1.43\times10^{-10}$ & $9.95\times10^{-8}$ & $8.22\times10^{-7}$ & $2.86\times10^{-7}$ & $5.47\times10^{-5}$ & $1.37\times10^{-3}$\\
\bottomrule
\end{tabular}
}
\end{table}

Redrawing every 500 iterations lowers the median error of the uniform rule and of the Sobol points by more than a factor of 1.3 on Burgers, AC and GL. It raises both median errors by more than this factor on RT, that of the uniform rule on KdV and that of the Sobol points on KS.
For RAD, redrawing removes the failed seeds of the fixed set on KS and RT and lowers the median error by more than this factor on AC, KS and RT; it raises the median error by more than this factor on Burgers, KdV and GL under either memory rule.
For PINNACLE-K, it removes the failed seeds of the fixed set on KS but not all of those on RT.

RAD-500-PD has a median error lower than that of vRBA-100-PD by more than a factor of 1.3 on Burgers, KS, GL and RT; on AC and KdV, the two medians are within this factor.

In the refresh protocols of Table~\ref{tab:main-results}, the PD rule (\ref{sec:ssbroyden}) resets the curvature memory only on Burgers and AC, and there in every run (Table~\ref{tab:app-memrule}).
On KdV, KS, GL and RT, the uniform, the RAD and the vRBA redraws with the PD rule therefore coincide with those with the memory kept.
On Burgers and AC, every seed of the RAD redraw and of the vRBA redraw ends with a higher error under the PD rule, by a median paired factor of up to 5.6 for RAD and, for vRBA, of 4.05 on Burgers and 1.46 on AC; on Burgers, so does every seed of the set of \cfg{\Kout}{\rho} rebuilt every 500 iterations.
For the uniform redraw on both benchmarks, the seeds do not resolve a difference between the two memory rules; for the rebuilt set on AC, the errors under the two rules are within a factor of~2.

Paired with its fixed set over six seeds, none of the three rebuild schedules of \cfg{\Kout}{\rho} in Table~\ref{tab:redraw} has a lower error on any benchmark.
With a rebuild every 500 iterations, the error is higher on RT with the memory kept and on Burgers and RT under the PD rule; with a new scramble every 500 iterations and a rebuild every 10{,}000 iterations, it is higher on GL and RT.
On the other benchmarks, the errors are within a factor of~2 or not resolved by the seeds.
The paired ratios, their intervals and the number of constructions of each rebuild schedule are in \ref{app:res-configs}.

\FloatBarrier

\section{Conclusions}\label{sec:conclusion}

We proposed \sled{}, a domain-importance adaptation method for the QN phase of two-phase PINN training that builds one weighted collocation set from the pre-trained parameters and keeps it fixed for the whole phase.
Its density mixes a uniform density, with the share $\mu$, and a density proportional to a score.
Its points are scrambled Sobol points transported to this density, with the weights $\omega_i=1/q(x_i)$.
We recommend \cfg{\Kout}{\rho}, whose score is the Christoffel function of the output-layer block of the loss-weighted residual-Jacobian rows and whose share is the rank correlation of this score with the squared norm of the full rows, clamped at zero.

On every benchmark, the median error of \cfg{\Kout}{\rho} is within a factor of 1.10 of the lowest median of the eight protocols implemented from the literature, whereas the median error of each of these protocols is at least a factor of 26 above that of \cfg{\Kout}{\rho} on at least one benchmark (Section~\ref{sec:res-protocols}).
Compared with RAD-500-PD, the most robust published protocol, the median error of \cfg{\Kout}{\rho} is lower by factors of 1.3 to 26 on every benchmark.
Compared with the fixed Sobol points, the set that \sled{} transports, it is lower by a factor of 172 on Burgers, 4.9 on AC and 45 on GL, and within a factor of~2 on KdV, KS and RT, where the set of \cfg{\Kout}{\rho} is close to the Sobol points.

At $n=16{,}384$, constructing the set of \cfg{\Kout}{\rho} takes 5--10\,s, at most 0.5\,\% of the QN-phase time (Section~\ref{sec:res-size}).
To come within a factor of 1.3 of the median error of \cfg{\Kout}{\rho} at $n=16{,}384$, the fixed Sobol points need a set larger by a factor of 4 on Burgers, 2 on AC and 4 on GL.
The design of a fixed set does not replace a minimum number of points: at $n=2{,}048$ and $n=4{,}096$, each fixed set of the set-size study fails to train on every seed on KS and RT.

On Burgers and AC, the two benchmarks on which the PD rule resets the curvature memory, the RAD redraw has a higher error under this rule than with the memory kept on every seed, by a median paired factor of up to 5.6 (Table~\ref{tab:app-memrule}).
Rebuilding the set of \cfg{\Kout}{\rho} during the QN phase does not lower its error on any benchmark and raises it on RT under each of the three rebuild schedules (Section~\ref{sec:res-redraw}).
In the ablation study, the kernel diagonal $\kappa$ and the residual magnitude $\lvert r\rvert$ in place of $\Kout$ at the share 0.5 raise the error on at least two benchmarks (Section~\ref{sec:res-configs}).
Each fixed share other than 0.75, in place of the share $\rho$, raises the error on at least one benchmark, and so do i.i.d.\ draws in place of the Sobol points and unit weights in place of the weights $1/q$.

This study is limited to rectangular space-time domains, because the density of \sled{} and its transport are defined on a tensor-product grid of cells of $\Omega$.
The default share $\mu=\max\{\rho,0\}$ is not derived (Section~\ref{sec:sled-share}).
No statement of this paper bounds the error after the QN phase.
It remains open below which set size no fixed set trains on a given problem (Section~\ref{sec:res-size}).

\appendix
\makeatletter
\@addtoreset{table}{section}
\@addtoreset{figure}{section}
\makeatother

\section{Details of the construction}\label{app:sled}

\begin{algorithm}[ht]
\caption{\textsc{KernelDiagonal} and \textsc{Nystr\"omLeverage}: $\kappa$ for the share $\rho$, and $\hat\ell$}
\label{alg:nystrom}
\begin{algorithmic}[1]
\REQUIRE $\theta_0$; loss weights $\alpha_1,\dots,\alpha_E$; pool $z_1,\dots,z_M$; for $\hat\ell$: $L=1{,}024$, $k=256$
\ENSURE $\kappa(z_j)$, or $\hat\ell(z_j)$, for $j\le M$
\STATE stacked residual $R(\theta)\in\mathbb R^{EM}$, $R(\theta)_{(e,j)}=\sqrt{\alpha_e}\,r_e(z_j;\theta)$, with Jacobian $J=\partial R/\partial\theta\,(\theta_0)\in\mathbb R^{EM\times P}$
\STATE\label{line:kdiag} \textsc{KernelDiagonal}: for $j=1,\dots,M$: the $E$ rows $J_{(e,j)}$, $e\le E$, of $J$ at $z_j$ (reverse mode); \ $\kappa(z_j)\gets\sum_{e}\|J_{(e,j)}\|_2^2$
\STATE \textsc{Nystr\"omLeverage}: $J_L\gets$ the $LE$ rows of $J$ at the landmarks $z_1,\dots,z_L$ (reverse mode)
\STATE $(\hat\sigma_l^2,v_l)_{l\le k}\gets$ leading eigenpairs of $J_LJ_L^\top/L$; drop every $l$ with $\hat\sigma_l^2\le10^{-10}\,\hat\sigma_1^2$
\FOR{each kept $l$}
\STATE $a_l\gets J_L^\top v_l$; \ $\tilde\psi_l\gets J a_l$ (one forward-mode product over the pool); \ $\tilde\psi_l\gets\tilde\psi_l/(L\hat\sigma_l^2)^{1/2}$
\STATE\label{line:nys-norm} $\hat\psi_l\gets\tilde\psi_l\big/\bigl(\tfrac1M\sum_{e,j}\tilde\psi_l(e,j)^2\bigr)^{1/2}$
\ENDFOR
\STATE $\lambda\gets10^{-4}\,\hat\sigma_1^2$; \ $\hat\ell(z_j)\gets\sum_{e}\sum_{l}\frac{\hat\sigma_l^2}{\hat\sigma_l^2+\lambda}\,\hat\psi_l(e,j)^2$
\end{algorithmic}
\end{algorithm}

\begin{algorithm}[ht]
\caption{\textsc{Transport}$(Q,\zeta)$: inverse Rosenblatt transform of the cell-value density}
\label{alg:transport}
\begin{algorithmic}[1]
\REQUIRE cell values $Q\ge0$ with a positive mean on a grid of $n_0\times\dots\times n_{d-1}$ cells of $[0,1)^d$, axis $0$ = time; $\zeta\in[0,1)^d$
\ENSURE $y\in[0,1)^d$ and $q(y)$, where $q$ interpolates $Q/\mathrm{mean}(Q)$ multilinearly between cell centers and, in the half cells at the boundary, is extended constantly along the normal axis
\STATE $A\gets Q$; \ $\pi\gets1$
\FOR{$a=0,\dots,d-1$}
\STATE $v\gets$ the mean of $A$ over the axes $a+1,\dots,d-1$ \hfill ($n_a$ values, at the centers $(i+\frac12)/n_a$)
\STATE $(y_a,\gamma)\gets$ \textsc{PLInverse}$(v,\zeta^{(a)})$; \ $\pi\gets\pi\,\gamma$
\STATE $A\gets A$ interpolated linearly along axis $a$ at $y_a$ and, in the half cells at the boundary, extended constantly \hfill (axis $a$ is removed)
\ENDFOR
\RETURN $y=(y_0,\dots,y_{d-1})$ and $q(y)=\pi$
\item[] \textbf{function} \textsc{PLInverse}$(v,\zeta)$
\STATE $p$ is the density on $[0,1]$ that equals $v_0$ on $[0,\frac h2]$, interpolates $v$ linearly between centers, and equals $v_{n_a-1}$ on $[1-\frac h2,1]$, $h=1/n_a$; its mass is $\mathrm{mean}(v)$, and $F$ is its distribution function
\RETURN $y$ with $F(y)=\zeta\,\mathrm{mean}(v)$ (a quadratic equation on the segment of $p$ that contains $y$) and $\gamma=p(y)/\mathrm{mean}(v)$
\end{algorithmic}
\end{algorithm}

The grid of line~1 of Algorithm~\ref{alg:sled} has $M=2^{m'}$ congruent cells, obtained by $m'$ halvings of the axes of $\Omega$.
The halvings are spread evenly over the axes, and the halvings that remain are assigned to the first axes, starting with time; for $n=16{,}384$, i.e., $M=2^{16}$, the grid has $256\times256$ cells for $d=2$ and $64\times32\times32$ for $d=3$.
Each cell holds one pool point, drawn uniformly with the seed~$s$.

For $\Kout$, let $P_{\mathrm{out}}$ be the number of output-layer parameters, and let $B\in\mathbb R^{EM\times P_{\mathrm{out}}}$ be the output-layer block on the pool, whose row $(e,j)$ is $\varphi_e^{\mathrm{out}}(z_j)^\top$ for $e=1,\dots,E$ and $j=1,\dots,M$.
We compute the thin singular value decomposition $B=\hat U\Sigma\hat V^\top$ and keep the singular values above the rank cut, $10^{-10}$ times the largest one.
The number of kept singular values is the numerical rank $\Nout$ of $B$.
It follows from Eq.~\eqref{eq:kout}, with the pseudoinverse of $\mathbf G_{\mathrm{out}}=B^\top B/M$ taken at the rank cut, that $\Kout(z_j)=M\sum_{e=1}^{E}\sum_{l=1}^{\Nout}\hat U_{(e,j),l}^2$.
Since each column of $\hat U$ has unit norm, the pool mean of $\Kout$ is exactly $\Nout$.
The score $\Kfeat$ is computed in the same way, with the same rank cut, from the matrix in $\mathbb R^{M\times P_{\mathrm{feat}}}$ whose $P_{\mathrm{feat}}$ columns are the last hidden features at the pool points and, where the output layer has a bias (KS, RT), a constant column.

The scrambled Sobol points are generated with a linear matrix scramble and a digital shift \citep{matousek1998l2}, which keeps the net property of the points, in particular the $(0,m,1)$-net property of coordinate~$0$ used in Proposition~\ref{prop:noharm}(iii).
The pool and the scramble are drawn from separate random streams derived from the seed~$s$ of Algorithm~\ref{alg:sled}, and the pre-trained parameters~$\theta_0$ are computed without the scramble; we therefore treat the scramble as independent of the density~$q$.
Algorithm~\ref{alg:transport} inverts $F_0,\dots,F_{d-1}$ of Eq.~\eqref{eq:rosenblatt} in closed form, since the time marginal of $q$ and each of its conditionals are piecewise-linear densities.

Computing the kernel diagonal $\kappa$ takes $ME$ backward passes of $\mathcal O(P)$ operations each.
For $\Kout$, forming $B$ takes $P_{\mathrm{out}}$ forward-mode derivatives of the residuals over the pool, and its thin singular value decomposition costs $\mathcal O(EM\,P_{\mathrm{out}}^2)$ operations; for $\Kfeat$, the decomposition costs $\mathcal O(M\,P_{\mathrm{feat}}^2)$ operations.
The score $\hat\ell$ needs $LE$ reverse-mode Jacobian rows, the eigendecomposition of their Gram matrix and at most $k$ forward-mode products over the pool.
The transport of Algorithm~\ref{alg:transport} costs at most $\mathcal O(M)$ operations per point.

\paragraph{The Nystr\"om estimate of the ridge leverage}\label{app:nystrom}

The score $\hat\ell$ of block~A of Table~\ref{tab:configs} is the Nystr\"om estimate of the ridge leverage $\ell_\lambda$ of Eq.~\eqref{eq:leverage} at the pool points (Algorithm~\ref{alg:nystrom}).
In the eigenpairs $(\sigma_l^2,\psi_l)$ of the tangent kernel $\Theta$ of the residual, with $\psi_l$ of unit norm, $\ell_\lambda(x)=\sum_{e}\sum_{l}\tfrac{\sigma_l^2}{\sigma_l^2+\lambda}\psi_l(e,x)^2$.
The estimate $\hat\ell$ replaces these eigenpairs by the $k$ leading eigenpairs estimated from the landmarks $z_1,\dots,z_L$, the first $L$ pool points in a random order, and extended to the pool.

\subsection{Diagnostics at the pre-trained parameters}\label{app:sled-diag}

\begin{table}[htbp]
\centering
\caption{Diagnostics of the scores and the sets at the pre-trained parameters. Medians over the ten seeds, for the rank correlations with the smallest and the largest value over the seeds in brackets; $n=16{,}384$, $M=2^{16}$. Last block: $\hat\kappa$ from 8 probes in place of $\kappa$ (\ref{app:sled-probes}); error ratio: median and interval as in \ref{app:stats}.}
\label{tab:app-diag}
\small
\resizebox{\linewidth}{!}{%
\begin{tabular}{@{}l*{6}{c}@{}}
\toprule
 & Burgers & AC & KdV & KS & GL & RT \\
\midrule
\multicolumn{7}{@{}l}{Output-layer block $B$ of $\Kout$ (pool mean of $\Kout$ equals $\Nout$)} \\
\quad numerical rank $\Nout$ / output-layer parameters $P_{\mathrm{out}}$ & 64/64 & 64/64 & 64/64 & 65/65 & 128/128 & 259/260 \\
\quad coherence $\coh(\Kout)=\max_{j\le M}\Kout(z_j)/\Nout$ & 58 & 18 & 12 & 23 & 88 & 23 \\
\midrule
\multicolumn{7}{@{}l}{Spearman rank correlations over the pool} \\
\quad $\Kout$ with $\kappa_{\mathrm{out}}$ & 0.35 {\footnotesize$[0.27, 0.51]$} & 0.16 {\footnotesize$[-0.07, 0.25]$} & 0.85 {\footnotesize$[0.81, 0.87]$} & 0.92 {\footnotesize$[0.88, 0.93]$} & 0.44 {\footnotesize$[0.27, 0.55]$} & 0.97 {\footnotesize$[0.96, 0.98]$} \\
\quad $\kappa_{\mathrm{out}}$ with $\kappa$ & 0.95 {\footnotesize$[0.93, 0.97]$} & 0.96 {\footnotesize$[0.92, 0.98]$} & 0.99 {\footnotesize$[0.97, 0.99]$} & 0.98 {\footnotesize$[0.96, 0.99]$} & 0.18 {\footnotesize$[0.09, 0.59]$} & 0.99 {\footnotesize$[0.98, 0.99]$} \\
\quad $\rho$: $\Kout$ with $\kappa$ & 0.37 {\footnotesize$[0.31, 0.55]$} & 0.13 {\footnotesize$[-0.03, 0.24]$} & 0.87 {\footnotesize$[0.82, 0.89]$} & 0.94 {\footnotesize$[0.92, 0.95]$} & 0.37 {\footnotesize$[0.31, 0.54]$} & 0.97 {\footnotesize$[0.96, 0.98]$} \\
\midrule
Largest point weight $\max_i\omega_i$ of the set of \cfg{\Kout}{\rho} & 2.00 & 2.86 & 1.12 & 1.06 & 2.51 & 1.03 \\
\midrule
\multicolumn{7}{@{}l}{Share $\max\{\rho,0\}$ with $\hat\kappa$ from 8 probes} \\
\quad median share & 0.42 & 0.13 & 0.84 & 0.89 & 0.40 & 0.96 \\
\quad change of the share, smallest and largest & $[-0.09, 0.13]$ & $[-0.07, 0.11]$ & $[-0.06, 0.01]$ & $[-0.11, -0.01]$ & $[-0.19, 0.17]$ & $[-0.02, 0.00]$ \\
\quad error ratio, $\hat\kappa$ to $\kappa$ & 0.95 {\footnotesize$[0.84, 0.98]$} & 1.00 {\footnotesize$[0.99, 1.00]$} & 0.95 {\footnotesize$[0.79, 1.10]$} & 0.93 {\footnotesize$[0.59, 1.86]$} & 0.96 {\footnotesize$[0.89, 1.31]$} & 1.12 {\footnotesize$[0.87, 1.27]$} \\
\bottomrule
\end{tabular}}
\end{table}

In Table~\ref{tab:app-diag}, the numerical rank is full on every benchmark except RT, where the column of $B$ for the output-layer bias of the pressure is zero, since the pressure enters the residuals only through its gradient.
Let $\kappa_{\mathrm{out}}(x)=\sum_{e=1}^{E}\|\varphi_e^{\mathrm{out}}(x)\|_2^2$ denote the kernel diagonal of the output-layer rows.
A value of $\rho$ below $1$ has two sources: the normalization of the output-layer rows by $\mathbf G_{\mathrm{out}}^{+}$, which separates $\Kout$ from $\kappa_{\mathrm{out}}$, and the restriction to the output layer, which separates $\kappa_{\mathrm{out}}$ from $\kappa$.
On Burgers and AC, the rank correlation of $\Kout$ with $\kappa_{\mathrm{out}}$ is lower than that of $\kappa_{\mathrm{out}}$ with $\kappa$, so the normalization of the output-layer rows dominates; on GL, that of $\kappa_{\mathrm{out}}$ with $\kappa$ is the lower one, so the restriction to the output layer dominates.
On AC, $\rho\le0$ on two of the ten seeds (19 and 23); on every other benchmark and seed, $\rho>0$.

\subsection{The share under an estimated kernel diagonal}\label{app:sled-probes}

The Hutchinson estimate \citep{hutchinson1990stochastic,bekas2007estimator} of $\kappa$,
\begin{equation*}
\hat\kappa(z_j)=\frac{1}{p}\sum_{i=1}^{p}\sum_{e=1}^{E}\bigl(J\xi_i\bigr)_{(e,j)}^2,
\end{equation*}
with the Jacobian $J$ of Algorithm~\ref{alg:nystrom} and $p$ Rademacher probes $\xi_i\in\{\pm1\}^P$, needs $p$ forward-mode products of $J$ with a probe over the pool instead of the $E$ residual-Jacobian rows of every pool point.
The last block of Table~\ref{tab:app-diag} shows how the share and the error change when $\rho$ is computed with $\hat\kappa$ from $p=8$ probes in place of $\kappa$, at the pre-trained parameters of the ten seeds.
With $\hat\kappa$, the share of a single seed changes by at most 0.19 (GL), and the error stays within a factor of~2 on every benchmark, with median ratios from 0.93 to 1.12 and no failed seed.
\FloatBarrier

\section{Statements and proofs}\label{app:statements}

\setcounter{proposition}{0}
\renewcommand{\theproposition}{B.\arabic{proposition}}

\subsection{Proof of \texorpdfstring{Proposition~\ref{prop:noharm}}{the defensive bounds}}\label{app:proof-noharm}

\begin{proof}
Let $0<\mu\le1$.
We begin with part~(i).
For the density of Eq.~\eqref{eq:density}, $g\ge0$ gives $q\ge\mu$.
For the interpolated density of Section~\ref{sec:sled-transport}, every cell value satisfies $Q_c=\mu+(1-\mu)\,g_c/\mathrm{mean}(g)\ge\mu$, and every value of the density, including the constant extension in the half cells at the boundary, is a convex combination of cell values.
Hence $q\ge\mu$ for both densities, and every point weight satisfies $\omega_i=1/q(x_i)\le1/\mu$.

Next, we show part~(ii).
Let $f$ be square-integrable on $\Omega$.
By part~(i), we have $(f/q)^2\,q=f^2/q\le f^2/\mu$, and integrating over $\Omega$ with respect to $\nu$ gives the first bound of part~(ii).
For $\mu<1$, we have $q=\mu+(1-\mu)\,p_g\ge(1-\mu)\,p_g$, so $f^2/q\le f^2/\bigl((1-\mu)\,p_g\bigr)$ where $p_g>0$; where $p_g=0$, the right-hand side is $+\infty$ for $f\neq0$, and both sides vanish for $f=0$ with the convention $0/0=0$.
Integrating over $\Omega$ with respect to $\nu$ gives the second bound of part~(ii).

It remains to show part~(iii).
Let $F_0$ be the distribution function of the time marginal of the interpolated density, as in Eq.~\eqref{eq:rosenblatt}, on the time axis $[0,1]$.
By part~(i), the time marginal has a density of at least $\mu$ on $[0,1]$, so $F_0(b)-F_0(a)\ge\mu(b-a)$ for $0\le a<b\le1$, and $F_0$ is continuous and strictly increasing.
Let $[a,b]\subseteq[0,1]$ satisfy $b-a\ge2/(\mu n)$, so that $F_0(b)-F_0(a)\ge2/n$.
Then the integer $j=\lceil nF_0(a)\rceil$ satisfies $F_0(a)\le j/n$ and $(j+1)/n\le F_0(a)+2/n\le F_0(b)\le1$, so $0\le j\le n-1$.
Hence the interval $[F_0^{-1}(j/n),F_0^{-1}((j+1)/n))$, which has mass $1/n$ under the time marginal, lies in $[a,b]$.
By property~(iii) of Section~\ref{sec:sled-properties}, the set has exactly one time in $[F_0^{-1}(j/n),F_0^{-1}((j+1)/n))$, and hence a time in $[a,b]$.
The affine map of $[0,1]$ onto $[\underline{x}_0,\overline{x}_0]$ multiplies lengths by $\overline{x}_0-\underline{x}_0$, which gives part~(iii).
This concludes the proof.
\end{proof}

The bounds of Proposition~\ref{prop:noharm} are sharp in the following sense.
In part~(i), for $\mu<1$, the smallest value of the interpolated density is $\mu+(1-\mu)\min_cg_c/\mathrm{mean}(g)$, so $q=\mu$ is attained if and only if the score vanishes at some pool point, and a point weight equals $1/\mu$ with positive probability if and only if the score vanishes at the pool points of all cells that enter the interpolation on a set of positive measure.
In part~(ii), the first bound is attained if and only if $f$ vanishes almost everywhere on $\{q>\mu\}$.
The second bound is attained only for $f=0$ almost everywhere, but its constant $(1-\mu)^{-1}$ cannot be lowered over all pools and scores: the supremum over $f\neq0$ of the ratio of its two sides is $(1-\mu)p_{\max}/(\mu+(1-\mu)p_{\max})$ with $p_{\max}=\max_cg_c/\mathrm{mean}(g)$, which tends to $1$ as the number of pool points grows if the score vanishes at all pool points but one.
In part~(iii), the constant $2$ cannot be lowered for a set that is known only to have one time in each interval of mass $1/n$ of the time marginal; we do not know whether it can be lowered for scrambled Sobol points.

\subsection{The constant of the mixture}\label{app:mixture}

Let $g\ge0$ be a score on $\Omega$ with positive mean $\bar g=\int_{\Omega}g\,\mathrm d\nu$ and finite coherence $\coh(g)=\operatorname{ess\,sup}g/\bar g$, which is at least $1$, and let $q_\mu=\mu+(1-\mu)\,g/\bar g$, $\mu\in[0,1]$, be the mixture density, with $g/q_\mu=0$ where $g=0$.
Section~\ref{sec:sled-rationale} uses the following lemma.

\begin{lemma}\label{lem:mixture}
Let $g$, $\bar g$, $\coh(g)$ and $q_\mu$ be as above.
Then
\[
\operatorname{ess\,sup}\frac{g}{q_\mu}=\frac{\coh(g)\,\bar g}{\mu+(1-\mu)\coh(g)}.
\]
This value is nondecreasing in $\mu$, and it equals $\bar g$ at $\mu=0$ and $\coh(g)\,\bar g$ at $\mu=1$, where $q_1$ is the uniform density.
\end{lemma}

\begin{proof}[Proof of Lemma~\ref{lem:mixture}]
Observe that the map $t\mapsto t/\bigl(\mu+(1-\mu)\,t/\bar g\bigr)$ is continuous and nondecreasing on $(0,\infty)$, since its derivative is $\mu/\bigl(\mu+(1-\mu)\,t/\bar g\bigr)^2\ge0$, and that it takes the value $g/q_\mu$ at $t=g$ where $g>0$.
Hence the essential supremum of $g/q_\mu$ is the value of the map at $t=\coh(g)\,\bar g$, the essential supremum of $g$, which gives the display.
Next, we note that the denominator $\mu+(1-\mu)\coh(g)=\coh(g)-\mu\bigl(\coh(g)-1\bigr)$ of the display is positive and nonincreasing in $\mu$, since $\coh(g)\ge1$, so the value is nondecreasing in $\mu$. Substituting $\mu=0$ and $\mu=1$ into the display gives $\bar g$ and $\coh(g)\,\bar g$, respectively.
This concludes the proof.
\end{proof}

The value $\bar g$ at $\mu=0$ is the smallest value of $\operatorname{ess\,sup}g/q$ over all densities $q$ on $\Omega$; see, e.g., \citep[Section~2, before Theorem~2.1]{cohen2017optimal} and \citep{hampton2015coherence}.

\subsection{The ridge leverage and Christoffel functions}\label{app:christoffel}

Let $\varphi_e$, $e=1,\dots,E$, be the tangent features of the residual (Section~\ref{sec:two-phase}), and let $\eta$ be a probability measure on $\Omega$ with $\int_{\Omega}\|\varphi_e\|_2^2\,\mathrm d\eta<\infty$ for every $e$, e.g., $\nu$ or the uniform measure on the pool.
Let $U\subseteq\mathbb R^P$ be a subspace of parameter directions with orthogonal projector $\Pi_U$, and let $\varphi^U_e=\Pi_U\varphi_e$.
We apply Lemma~\ref{lem:christoffel} to $U=\mathbb R^P$ and to the coordinate subspace $U_{\mathrm{out}}$ of the output-layer parameters, for which $\varphi^{U_{\mathrm{out}}}_e(x)$ holds the entries of $\varphi^{\mathrm{out}}_e(x)$ and zeros elsewhere.
With $\mathbf G_U=\int_{\Omega}\sum_{e=1}^{E}\varphi^U_e\varphi^{U\top}_e\,\mathrm d\eta$, we define, for $\lambda>0$ and $x\in\Omega$,
\[
\ell^U_\lambda(x)=\sum_{e=1}^{E}\varphi^U_e(x)^\top(\mathbf G_U+\lambda I)^{-1}\varphi^U_e(x),\qquad
K_U(x)=\sum_{e=1}^{E}\varphi^U_e(x)^\top\mathbf G_U^{+}\varphi^U_e(x).
\]
Here, $\mathbf G_U^{+}$ denotes the Moore--Penrose pseudoinverse of $\mathbf G_U$, and $K_U$ is called the Christoffel function of the space $\mathcal F_U$ of the functions $x\mapsto\bigl(\varphi^U_e(x)^\top a\bigr)_{e=1}^{E}$ with $a\in U$.
For $U=\mathbb R^P$, the space $\mathcal F=\mathcal F_{\mathbb R^P}$ is called the residual tangent space.
For $U=\mathbb R^P$ and $\eta=\nu$, we have $\mathbf G_U=\mathbf G$ and $\ell^U_\lambda=\ell_\lambda$ of Eq.~\eqref{eq:leverage}.
For $U=U_{\mathrm{out}}$ and the uniform measure on the pool, we write $\ell^{\mathrm{out}}_\lambda$ for $\ell^{U_{\mathrm{out}}}_\lambda$, and $K_{U_{\mathrm{out}}}$ is $\Kout$ of Eq.~\eqref{eq:kout}.

\begin{lemma}\label{lem:christoffel}
Let $U$ and $\eta$ be as above. Then the following holds.
\begin{enumerate}[label=(\alph*)]
\item For $\eta$-almost every $x\in\Omega$, the function $\lambda\mapsto\ell^U_\lambda(x)$ increases to $K_U(x)$ as $\lambda\downarrow0$.
Moreover, $\int_{\Omega}K_U\,\mathrm d\eta=\operatorname{rank}\mathbf G_U$; for one residual, see, e.g., \citep[Section~1.3, Eq.~(1.10)]{cohen2017optimal}.
If $U=U_{\mathrm{out}}$ and $\eta$ is the uniform measure on the pool, then $\ell^{\mathrm{out}}_\lambda$ increases at every pool point to $\Kout$, since every pool point has positive $\eta$-measure.
For $U=\mathbb R^P$ and $\eta=\nu$, $\ell_\lambda$ increases $\nu$-almost everywhere to $K_{\mathbb R^P}$, the Christoffel function of the residual tangent space $\mathcal F$.
\item For every $x\in\Omega$, $\lambda\,\ell^U_\lambda(x)\to\sum_{e=1}^{E}\|\varphi^U_e(x)\|_2^2$ as $\lambda\to\infty$.
For $U=\mathbb R^P$, this limit is the kernel diagonal $\kappa(x)$ of Eq.~\eqref{eq:kappa}, and for $U=U_{\mathrm{out}}$, it is $\kappa_{\mathrm{out}}(x)$.
\end{enumerate}
\end{lemma}

\begin{proof}[Proof of Lemma~\ref{lem:christoffel}]
Let $\mathbf G_U=\sum_j\sigma_ju_ju_j^\top$, with orthonormal $u_j$ and $\sigma_j>0$, be the spectral decomposition of $\mathbf G_U$, so that $\mathbf G_U^+=\sum_j\sigma_j^{-1}u_ju_j^\top$.
For $a\in\ker\mathbf G_U$, we have $\int_{\Omega}\sum_e(\varphi^U_e{}^\top a)^2\,\mathrm d\eta=a^\top\mathbf G_Ua=0$, so a basis of $\ker\mathbf G_U$ gives one $\eta$-null set off which every $\varphi^U_e(x)$ lies in $\operatorname{ran}\mathbf G_U=(\ker\mathbf G_U)^\perp$.
For such $x$, expanding $\varphi^U_e(x)$ in the eigenvectors $u_j$ of $\mathbf G_U+\lambda I$ gives $\ell^U_\lambda(x)=\sum_e\sum_j(u_j^\top\varphi^U_e(x))^2/(\sigma_j+\lambda)$, whose terms do not decrease as $\lambda\downarrow0$ and sum to $K_U(x)=\sum_e\sum_j(u_j^\top\varphi^U_e(x))^2/\sigma_j$ in the limit.
Moreover, $\int_{\Omega}K_U\,\mathrm d\eta=\operatorname{tr}(\mathbf G_U^+\mathbf G_U)=\operatorname{tr}\bigl(\sum_ju_ju_j^\top\bigr)=\operatorname{rank}\mathbf G_U$, which completes part~(a).
Finally, $\lambda\,\ell^U_\lambda(x)=\sum_e\varphi^U_e(x)^\top\lambda(\mathbf G_U+\lambda I)^{-1}\varphi^U_e(x)$ and $\lambda(\mathbf G_U+\lambda I)^{-1}\to I$ as $\lambda\to\infty$, so $\lambda\,\ell^U_\lambda(x)\to\sum_e\|\varphi^U_e(x)\|_2^2$, which is part~(b) and concludes the proof.
\end{proof}

Where $\varphi^U_e(x)\notin\operatorname{ran}\mathbf G_U$ for some $e$, $\ell^U_\lambda(x)$ tends to infinity as $\lambda\downarrow0$; under the uniform measure on the pool, no pool point is of this kind.

For $E=1$, $K_{\mathbb R^P}$ is the tangent-space Christoffel function of \citet{gruhlke2024optimal}.
Lemma~\ref{lem:christoffel} concerns the exact ridge leverage, not its Nystr\"om estimate $\hat\ell$ (\ref{app:nystrom}).

As a description, not a bound, a Christoffel function gives every direction of its feature space the same total mass, and the ridge leverage does so for the directions above the ridge level~$\lambda$.
However, $\kappa$ weights each direction by the corresponding eigenvalue of $\Theta$ and so, when a few eigenvalues of $\Theta$ dominate, concentrates the score-only set of $\kappa$ on their directions.

\section{Additional results}\label{app:results}

\subsection{Set size, time per QN iteration and share}
Table~\ref{tab:app-size} gives the medians of Fig.~\ref{fig:size}.
On KdV and KS, \cfg{\Kout}{\rho} reaches with $n=8{,}192$ the error that the fixed uniform set reaches with $n=16{,}384$, a set larger by a factor of 2.

\begin{table}[!htbp]
\centering
\caption{Relative $L^2$ error against the set size $n$ for the fixed sets of Fig.~\ref{fig:size}. Median over six seeds. Bold: for each benchmark and set size, the lowest median and every median within a factor of 1.3 of it, except medians with a failed seed. {} \protect\nfail{$k$}: $k$ seeds failed to train.}
\label{tab:app-size}
\footnotesize
\resizebox{\linewidth}{!}{\begin{tabular}{@{}c*{4}{c}@{\hspace{10pt}}*{4}{c}@{}}
\toprule
$n$ & Uniform & Sobol & RAD & \cfg{\Kout}{\rho} & Uniform & Sobol & RAD & \cfg{\Kout}{\rho}\\
\midrule
 & \multicolumn{4}{c}{\emph{Burgers}} & \multicolumn{4}{c}{\emph{KS}}\\
\cmidrule(lr){2-5}\cmidrule(l){6-9}
$2^{11}$ & $2.90\times10^{-3}$\nfail{4} & $1.71\times10^{-3}$\nfail{4} & $2.48\times10^{-5}$ & $\mathbf{2.86\times10^{-9}}$ & $1.26\times10^{-1}$\nfail{6} & $1.38\times10^{-1}$\nfail{6} & $1.27\times10^{-1}$\nfail{6} & $1.14\times10^{-1}$\nfail{6}\\
$2^{12}$ & $5.17\times10^{-5}$ & $3.25\times10^{-5}$ & $3.68\times10^{-7}$ & $\mathbf{4.34\times10^{-10}}$ & $1.34\times10^{-1}$\nfail{6} & $9.19\times10^{-2}$\nfail{6} & $1.18\times10^{-1}$\nfail{6} & $6.11\times10^{-2}$\nfail{6}\\
$2^{13}$ & $7.06\times10^{-6}$ & $1.58\times10^{-6}$ & $3.05\times10^{-9}$ & $\mathbf{1.47\times10^{-10}}$ & $8.05\times10^{-2}$\nfail{6} & $3.78\times10^{-6}$ & $5.87\times10^{-2}$\nfail{6} & $\mathbf{4.81\times10^{-7}}$\\
$2^{14}$ & $1.94\times10^{-7}$ & $1.45\times10^{-8}$ & $6.07\times10^{-10}$ & $\mathbf{1.39\times10^{-10}}$ & $1.43\times10^{-6}$ & $\mathbf{2.06\times10^{-7}}$ & $9.67\times10^{-3}$\nfail{3} & $\mathbf{2.42\times10^{-7}}$\\
$2^{15}$ & $5.24\times10^{-9}$ & $4.32\times10^{-10}$ & $3.38\times10^{-10}$ & $\mathbf{1.22\times10^{-10}}$ & $5.86\times10^{-7}$ & $\mathbf{1.31\times10^{-7}}$ & $7.62\times10^{-7}$ & $1.78\times10^{-7}$\\
$2^{16}$ & $2.76\times10^{-10}$ & $\mathbf{1.21\times10^{-10}}$ & $2.76\times10^{-10}$ & $\mathbf{1.24\times10^{-10}}$ & $3.22\times10^{-7}$ & $\mathbf{8.79\times10^{-8}}$ & $6.30\times10^{-7}$ & $1.23\times10^{-7}$\\
\addlinespace[3pt]
 & \multicolumn{4}{c}{\emph{AC}} & \multicolumn{4}{c}{\emph{GL}}\\
\cmidrule(lr){2-5}\cmidrule(l){6-9}
$2^{11}$ & $3.43\times10^{-4}$ & $1.24\times10^{-4}$ & $1.41\times10^{-4}$ & $\mathbf{6.00\times10^{-6}}$ & $7.13\times10^{-2}$\nfail{6} & $4.81\times10^{-2}$\nfail{5} & $1.26\times10^{-2}$\nfail{1} & $\mathbf{1.67\times10^{-3}}$\\
$2^{12}$ & $1.55\times10^{-5}$ & $9.00\times10^{-6}$ & $4.98\times10^{-5}$ & $\mathbf{5.45\times10^{-7}}$ & $3.32\times10^{-2}$\nfail{3} & $2.75\times10^{-2}$\nfail{4} & $3.69\times10^{-3}$ & $\mathbf{6.76\times10^{-5}}$\\
$2^{13}$ & $4.42\times10^{-6}$ & $1.87\times10^{-6}$ & $3.48\times10^{-6}$ & $\mathbf{1.28\times10^{-7}}$ & $1.15\times10^{-2}$ & $7.09\times10^{-3}$ & $8.16\times10^{-4}$ & $\mathbf{3.22\times10^{-5}}$\\
$2^{14}$ & $2.02\times10^{-6}$ & $4.84\times10^{-7}$ & $9.32\times10^{-7}$ & $\mathbf{9.90\times10^{-8}}$ & $3.28\times10^{-3}$ & $1.56\times10^{-3}$ & $5.84\times10^{-5}$ & $\mathbf{3.16\times10^{-5}}$\\
$2^{15}$ & $1.55\times10^{-7}$ & $\mathbf{1.04\times10^{-7}}$ & $2.64\times10^{-7}$ & $\mathbf{9.88\times10^{-8}}$ & $1.82\times10^{-4}$ & $1.62\times10^{-4}$ & $5.63\times10^{-5}$ & $\mathbf{3.48\times10^{-5}}$\\
$2^{16}$ & $\mathbf{1.02\times10^{-7}}$ & $\mathbf{9.97\times10^{-8}}$ & $\mathbf{1.03\times10^{-7}}$ & $\mathbf{9.92\times10^{-8}}$ & $\mathbf{3.74\times10^{-5}}$ & $\mathbf{3.14\times10^{-5}}$ & $4.84\times10^{-5}$ & $\mathbf{3.10\times10^{-5}}$\\
\addlinespace[3pt]
 & \multicolumn{4}{c}{\emph{KdV}} & \multicolumn{4}{c}{\emph{RT}}\\
\cmidrule(lr){2-5}\cmidrule(l){6-9}
$2^{11}$ & $2.49\times10^{-3}$ & $\mathbf{1.17\times10^{-3}}$ & $2.20\times10^{-3}$ & $\mathbf{1.04\times10^{-3}}$ & $2.23\times10^{-1}$\nfail{6} & $1.96\times10^{-1}$\nfail{6} & $2.22\times10^{-1}$\nfail{6} & $1.98\times10^{-1}$\nfail{6}\\
$2^{12}$ & $8.95\times10^{-4}$ & $4.59\times10^{-4}$ & $5.56\times10^{-4}$ & $\mathbf{4.33\times10^{-6}}$ & $2.28\times10^{-1}$\nfail{6} & $1.64\times10^{-1}$\nfail{6} & $2.15\times10^{-1}$\nfail{6} & $1.72\times10^{-1}$\nfail{6}\\
$2^{13}$ & $1.02\times10^{-6}$ & $\mathbf{6.03\times10^{-7}}$ & $1.46\times10^{-6}$ & $\mathbf{6.41\times10^{-7}}$ & $1.65\times10^{-1}$\nfail{6} & $1.07\times10^{-1}$\nfail{4} & $2.11\times10^{-1}$\nfail{6} & $1.22\times10^{-1}$\nfail{4}\\
$2^{14}$ & $\mathbf{6.46\times10^{-7}}$ & $\mathbf{6.70\times10^{-7}}$ & $\mathbf{7.64\times10^{-7}}$ & $\mathbf{6.47\times10^{-7}}$ & $\mathbf{4.94\times10^{-4}}$ & $\mathbf{4.66\times10^{-4}}$ & $6.32\times10^{-4}$\nfail{2} & $\mathbf{4.51\times10^{-4}}$\\
$2^{15}$ & $\mathbf{5.87\times10^{-7}}$ & $\mathbf{6.24\times10^{-7}}$ & $\mathbf{7.40\times10^{-7}}$ & $\mathbf{6.32\times10^{-7}}$ & $6.09\times10^{-4}$\nfail{1} & $\mathbf{6.14\times10^{-4}}$ & $\mathbf{7.46\times10^{-4}}$ & $\mathbf{7.06\times10^{-4}}$\\
$2^{16}$ & $\mathbf{6.81\times10^{-7}}$ & $\mathbf{6.11\times10^{-7}}$ & $\mathbf{7.23\times10^{-7}}$ & $\mathbf{6.27\times10^{-7}}$ & $\mathbf{7.04\times10^{-4}}$ & $\mathbf{7.54\times10^{-4}}$ & $1.04\times10^{-3}$ & $\mathbf{8.02\times10^{-4}}$\\
\bottomrule
\end{tabular}
}
\end{table}

\begin{figure}[!htbp]
\centering
\includegraphics[width=\linewidth]{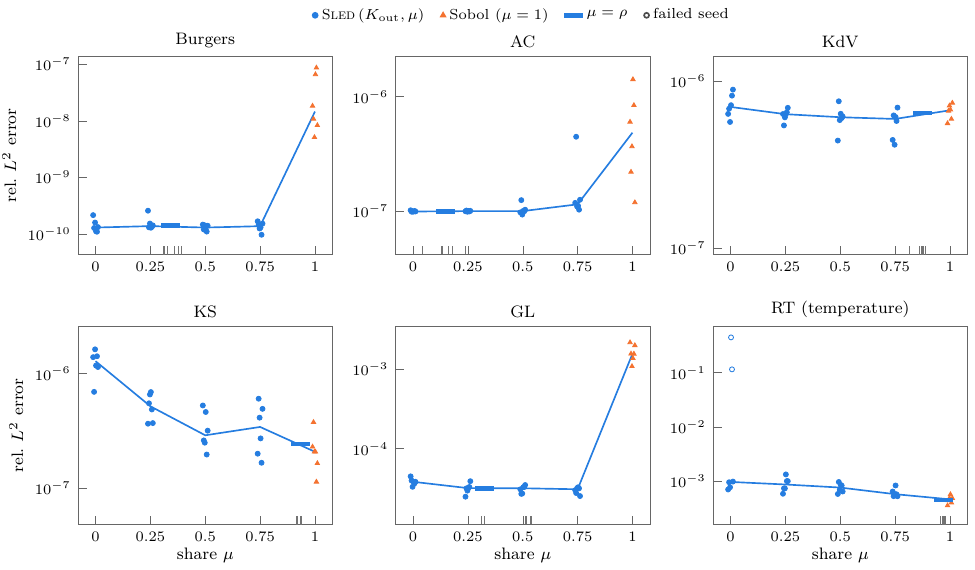}
\caption{Relative $L^2$ error of \cfg{\Kout}{\mu} against the share $\mu$. $n=16{,}384$, six seeds; one marker per seed, lines through the medians, failed seeds as open markers; the Sobol points at $\mu=1$. Bar: the median error at the default share, placed at the median default share of these seeds; ticks on the axis: the share $\rho$ of each seed.}\label{fig:share-sens}
\end{figure}

\FloatBarrier
{\centering
\captionof{table}{Time per QN iteration in milliseconds against the set size $n$, for one collocation set per benchmark and set size; the time per iteration does not depend on the rule that builds the set.}
\label{tab:app-runtime-n}
\small
\begin{tabular}{@{}l*{6}{c}@{}}
\toprule
& \multicolumn{6}{c}{$n$}\\
\cmidrule(l){2-7}
Benchmark & 2{,}048 & 4{,}096 & 8{,}192 & 16{,}384 & 32{,}768 & 65{,}536\\
\midrule
Burgers & 18.9 & 21.7 & 24.7 & 28.8 & 39.7 & 58.2\\
AC & 19.0 & 21.2 & 26.2 & 29.9 & 41.9 & 63.8\\
KdV & 21.4 & 25.2 & 30.6 & 37.1 & 54.5 & 85.1\\
KS & 25.5 & 31.1 & 35.8 & 44.1 & 68.0 & 114.1\\
GL & 32.0 & 32.7 & 38.4 & 45.5 & 64.6 & 98.9\\
RT & 34.0 & 36.1 & 44.7 & 58.1 & 90.0 & 143.9\\
\bottomrule
\end{tabular}~
\par}
\medskip

\subsection{Paired comparisons and the memory rule}\label{app:res-configs}
Table~\ref{tab:app-ratios} pairs every protocol of the main comparison with \cfg{\Kout}{\rho} seed by seed.
Table~\ref{tab:configs-full} gives the median ratios of Table~\ref{tab:configs} with their intervals and, in block~D, the rebuilt sets of \cfg{\Kout}{\rho} of Table~\ref{tab:redraw} paired with the fixed set.
In block~D, the two schedules with a rebuild every 500 QN iterations, (i)~with the curvature memory kept and (ii)~with the PD rule, construct the set 80 times per QN phase, and schedule~(iii) constructs it four times and draws a new scramble 80 times.
Table~\ref{tab:app-memrule} pairs, seed by seed, each run under the PD rule with the run with the memory kept, for the uniform, RAD and vRBA redraws of Table~\ref{tab:redraw} and for the set of \cfg{\Kout}{\rho} rebuilt every 500 iterations (block~D of Table~\ref{tab:configs-full}, schedules (ii) and (i)).

\begin{table}[!htbp]
\centering
\caption{Main comparison paired with \cfg{\Kout}{\rho}, $n=16{,}384$, ten seeds: median paired ratio of the error of the protocol to that of \cfg{\Kout}{\rho}, interval of \ref{app:stats}, and number $k$ of seeds on which \cfg{\Kout}{\rho} has the lower error.}
\label{tab:app-ratios}
\footnotesize
\begin{tabular}{@{}l*{3}{r@{\hspace{3pt}}l@{\hspace{3pt}}r}@{}}
\toprule
 & \multicolumn{3}{c}{Burgers} & \multicolumn{3}{c}{AC} & \multicolumn{3}{c}{KdV}\\
\cmidrule(lr){2-4}\cmidrule(lr){5-7}\cmidrule(l){8-10}
\textbf{Protocol} & ratio & interval & $k$ & ratio & interval & $k$ & ratio & interval & $k$\\
\midrule
\cfg{\Kout}{0.75} & $0.94$ & {\scriptsize$[0.84,\,1.01]$} & $4$ & $1.17$ & {\scriptsize$[1.05,\,2.14]$} & $10$ & $0.92$ & {\scriptsize$[0.77,\,1.00]$} & $1$\\
\cfg{\Kfeat}{0.75} & $1.05$ & {\scriptsize$[0.88,\,1.41]$} & $6$ & $1.13$ & {\scriptsize$[1.00,\,1.70]$} & $9$ & $0.89$ & {\scriptsize$[0.84,\,1.13]$} & $2$\\
Sobol & $150$ & {\scriptsize$[52,\,520]$} & $10$ & $4.90$ & {\scriptsize$[2.16,\,11]$} & $10$ & $0.97$ & {\scriptsize$[0.82,\,1.10]$} & $4$\\
Uniform & $1100$ & {\scriptsize$[410,\,3300]$} & $10$ & $9.96$ & {\scriptsize$[1.33,\,33]$} & $9$ & $1.02$ & {\scriptsize$[0.91,\,1.16]$} & $5$\\
RAD & $3.66$ & {\scriptsize$[2.75,\,7.53]$} & $10$ & $9.31$ & {\scriptsize$[1.33,\,35]$} & $10$ & $1.19$ & {\scriptsize$[1.01,\,1.37]$} & $9$\\
PINNACLE-K & $3.21$ & {\scriptsize$[2.42,\,3.99]$} & $10$ & $1.10$ & {\scriptsize$[1.04,\,7.86]$} & $9$ & $4000$ & {\scriptsize$[2700,\,9400]$} & $10$\\
PINNACLE-S & $270$ & {\scriptsize$[81,\,650]$} & $10$ & $4900$ & {\scriptsize$[27,\,6\times10^{5}]$} & $10$ & $3\times10^{4}$ & {\scriptsize$[1\times10^{4},\,1\times10^{5}]$} & $10$\\
Uniform-500-PD & $350$ & {\scriptsize$[130,\,940]$} & $10$ & $2.78$ & {\scriptsize$[1.81,\,12]$} & $10$ & $1.75$ & {\scriptsize$[1.69,\,1.98]$} & $10$\\
RAD-500-PD & $25$ & {\scriptsize$[20,\,34]$} & $10$ & $1.34$ & {\scriptsize$[1.20,\,1.65]$} & $10$ & $1.64$ & {\scriptsize$[1.58,\,1.74]$} & $10$\\
vRBA-100-PD & $46$ & {\scriptsize$[38,\,68]$} & $10$ & $1.66$ & {\scriptsize$[1.51,\,2.28]$} & $10$ & $1.89$ & {\scriptsize$[1.58,\,2.03]$} & $10$\\
\midrule
 & \multicolumn{3}{c}{KS} & \multicolumn{3}{c}{GL} & \multicolumn{3}{c}{RT}\\
\cmidrule(lr){2-4}\cmidrule(lr){5-7}\cmidrule(l){8-10}
\textbf{Protocol} & ratio & interval & $k$ & ratio & interval & $k$ & ratio & interval & $k$\\
\midrule
\cfg{\Kout}{0.75} & $1.75$ & {\scriptsize$[0.63,\,2.68]$} & $6$ & $0.96$ & {\scriptsize$[0.82,\,1.13]$} & $3$ & $1.28$ & {\scriptsize$[1.11,\,1.48]$} & $10$\\
\cfg{\Kfeat}{0.75} & $1.00$ & {\scriptsize$[0.61,\,1.57]$} & $4$ & $1.00$ & {\scriptsize$[0.85,\,1.08]$} & $6$ & $1.27$ & {\scriptsize$[0.96,\,1.52]$} & $8$\\
Sobol & $1.00$ & {\scriptsize$[0.71,\,1.93]$} & $5$ & $47$ & {\scriptsize$[33,\,59]$} & $10$ & $1.00$ & {\scriptsize$[0.78,\,1.14]$} & $5$\\
Uniform & $5.77$ & {\scriptsize$[3.13,\,19]$} & $10$ & $94$ & {\scriptsize$[48,\,140]$} & $10$ & $1.03$ & {\scriptsize$[0.83,\,1.92]$} & $7$\\
RAD & $68$ & {\scriptsize$[14,\,9\times10^{4}]$} & $10$ & $2.02$ & {\scriptsize$[1.64,\,9.82]$} & $10$ & $36$ & {\scriptsize$[1.18,\,200]$} & $10$\\
PINNACLE-K & $6\times10^{5}$ & {\scriptsize$[4\times10^{5},\,8\times10^{5}]$} & $10$ & $11$ & {\scriptsize$[7.71,\,17]$} & $10$ & $1100$ & {\scriptsize$[870,\,1200]$} & $10$\\
PINNACLE-S & $7\times10^{5}$ & {\scriptsize$[5\times10^{5},\,9\times10^{5}]$} & $10$ & $3.49$ & {\scriptsize$[2.61,\,5.08]$} & $10$ & $1100$ & {\scriptsize$[900,\,1200]$} & $10$\\
Uniform-500-PD & $8.72$ & {\scriptsize$[5.89,\,12]$} & $10$ & $9.62$ & {\scriptsize$[6.76,\,13]$} & $10$ & $2.81$ & {\scriptsize$[1.78,\,4.18]$} & $10$\\
RAD-500-PD & $5.85$ & {\scriptsize$[4.64,\,11]$} & $10$ & $4.13$ & {\scriptsize$[2.94,\,6.66]$} & $10$ & $4.15$ & {\scriptsize$[3.40,\,5.85]$} & $10$\\
vRBA-100-PD & $12$ & {\scriptsize$[4.05,\,14]$} & $10$ & $13$ & {\scriptsize$[8.01,\,21]$} & $10$ & $6.10$ & {\scriptsize$[5.14,\,7.12]$} & $10$\\
\bottomrule
\end{tabular}~
\end{table}

\begin{table}[!htbp]
\centering
\footnotesize
\caption{Ablation study and rebuilt sets: in blocks A to C, the median ratios and marks of Table~\ref{tab:configs} with the interval of \ref{app:stats} in brackets (seed counts and failed seeds in Table~\ref{tab:configs}); in block~D, the rebuilt sets of \cfg{\Kout}{\rho} of Table~\ref{tab:redraw} paired with the fixed set, with the same entries and the number of seeds with a lower error than the fixed set.}
\label{tab:configs-full}
\resizebox{\linewidth}{!}{\begin{tabular}{@{}lcccccc@{}}
\toprule
Configuration & Burgers & AC & KdV & KS & GL & RT\\
\midrule
\multicolumn{7}{@{}l}{\emph{A.\ Score in place of $\Kout$ at a fixed share $\mu$; reference: \cfg{\Kout}{\mu} with the same share $\mu$}}\\
\cfg{\hat\ell}{0} & 1.86 {\tiny[0.90, 7.12]} & 1.00 {\tiny[0.99, 1.03]} & 0.92 {\tiny[0.79, 1.09]} & $3\times10^{4}$$\uparrow$ {\tiny[21, $6\times10^{4}$]} & 2.51$\uparrow$ {\tiny[1.84, 4.51]} & 480$\uparrow$ {\tiny[1.05, 660]}\\
\cfg{\hat\ell}{0.25} & 1.27 {\tiny[0.63, 1.62]} & 1.02 {\tiny[0.99, 1.02]} & 0.95 {\tiny[0.78, 1.10]} & 1.93 {\tiny[0.58, 6.38]} & 1.03 {\tiny[0.74, 1.29]} & 130$\uparrow$ {\tiny[0.78, 500]}\\
\cfg{\hat\ell}{0.5} & 1.29 {\tiny[1.05, 1.75]} & 1.04 {\tiny[0.78, 1.24]} & 0.91 {\tiny[0.70, 1.43]} & 1.43 {\tiny[0.92, 2.95]} & 1.06 {\tiny[0.86, 1.25]} & 1.03 {\tiny[0.77, 270]}\\
\cfg{\hat\ell}{0.75} & 1.10 {\tiny[0.85, 2.04]} & 0.98 {\tiny[0.74, 1.30]} & 1.13 {\tiny[0.93, 1.26]} & 0.98 {\tiny[0.61, 2.12]} & 0.96 {\tiny[0.63, 1.23]} & 1.02 {\tiny[0.78, 1.15]}\\
\cfg{\Kfeat}{0.5} & 0.98 {\tiny[0.96, 1.12]} & 1.00 {\tiny[0.80, 1.02]} & 1.05 {\tiny[0.76, 1.23]} & 0.50 {\tiny[0.23, 1.36]} & 1.03 {\tiny[0.85, 1.34]} & 0.90 {\tiny[0.54, 1.18]}\\
\cfg{\Kfeat}{0.75} & 1.15 {\tiny[0.94, 1.68]} & 0.91 {\tiny[0.73, 1.22]} & 1.09 {\tiny[0.85, 1.23]} & 0.73 {\tiny[0.35, 1.62]} & 0.97 {\tiny[0.85, 1.15]} & 1.01 {\tiny[0.79, 1.13]}\\
\cfg{\kappa}{0.5} & 1.38$\uparrow$ {\tiny[1.18, 2.22]} & 22$\uparrow$ {\tiny[12, 29]} & 1.00 {\tiny[0.77, 1.37]} & 2.81$\uparrow$ {\tiny[1.12, 5.02]} & 4.80$\uparrow$ {\tiny[3.33, 8.81]} & 1.00 {\tiny[0.88, 320]}\\
\cfg{\lvert r\rvert}{0.5} & 1.80$\uparrow$ {\tiny[1.22, 4.21]} & 6.87$\uparrow$ {\tiny[1.91, 19]} & 1.09 {\tiny[0.84, 1.28]} & 2.62 {\tiny[0.86, 6.30]} & 1.72 {\tiny[0.97, 3.64]} & 0.82 {\tiny[0.72, 0.98]}\\
\addlinespace
\multicolumn{7}{@{}l}{\emph{B.\ Fixed share in place of $\rho$, score $\Kout$; reference: \cfg{\Kout}{\rho}}}\\
\cfg{\Kout}{1} (the Sobol points) & 150$\uparrow$ {\tiny[52, 520]} & 4.90$\uparrow$ {\tiny[2.16, 11]} & 0.97 {\tiny[0.82, 1.10]} & 1.00 {\tiny[0.71, 1.93]} & 47$\uparrow$ {\tiny[33, 59]} & 1.00 {\tiny[0.78, 1.14]}\\
\cfg{\Kout}{0.75} & 0.94 {\tiny[0.84, 1.01]} & 1.17 {\tiny[1.05, 2.14]} & 0.92 {\tiny[0.77, 1.00]} & 1.75 {\tiny[0.63, 2.68]} & 0.96 {\tiny[0.82, 1.13]} & 1.28 {\tiny[1.11, 1.48]}\\
\cfg{\Kout}{0.5} & 0.89 {\tiny[0.83, 1.03]} & 1.01 {\tiny[0.93, 1.22]} & 0.95 {\tiny[0.76, 1.30]} & 1.37 {\tiny[0.74, 4.31]} & 0.96 {\tiny[0.80, 1.30]} & 1.55$\uparrow$ {\tiny[1.18, 2.50]}\\
\cfg{\Kout}{0.25} & 1.01 {\tiny[0.88, 1.75]} & 1.00 {\tiny[0.99, 1.01]} & 1.00 {\tiny[0.80, 1.35]} & 2.02$\uparrow$ {\tiny[1.64, 6.44]} & 1.01 {\tiny[0.67, 1.45]} & 1.87$\uparrow$ {\tiny[1.34, 2.47]}\\
\cfg{\Kout}{0} & 0.88 {\tiny[0.82, 1.46]} & 1.00 {\tiny[0.97, 1.03]} & 1.14 {\tiny[1.01, 1.27]} & 5.98$\uparrow$ {\tiny[2.37, 11]} & 1.20 {\tiny[1.01, 1.43]} & 2.44$\uparrow$ {\tiny[1.61, 620]}\\
\addlinespace
\multicolumn{7}{@{}l}{\emph{C.\ Point set, weights or scramble changed; reference: the same configuration, built by Algorithm~\ref{alg:sled} with the scramble of the seed}}\\
\cfg{\Kout}{\rho}, i.i.d.\ draws from $q$ & 1.74 {\tiny[1.00, 3.04]} & 1.05 {\tiny[0.92, 1.58]} & 0.93 {\tiny[0.69, 1.48]} & 6.63$\uparrow$ {\tiny[1.74, 3100]} & 1.19 {\tiny[0.65, 1.24]} & 1.19 {\tiny[0.60, 400]}\\
\cfg{\Kout}{\rho}, unit weights & 2.81$\uparrow$ {\tiny[2.01, 3.32]} & 1.02 {\tiny[0.99, 1.03]} & 1.10 {\tiny[1.00, 1.16]} & 0.93 {\tiny[0.69, 3.02]} & 2.57$\uparrow$ {\tiny[1.93, 3.33]} & 0.92 {\tiny[0.84, 1.17]}\\
\cfg{\Kout}{0.5}, i.i.d.\ draws from $q$ & 1.31 {\tiny[1.23, 1.59]} & 1.02 {\tiny[0.91, 1.52]} & 1.02 {\tiny[0.94, 1.33]} & 3.90$\uparrow$ {\tiny[2.18, 20]} & 1.03 {\tiny[0.78, 1.39]} & 3.45$\uparrow$ {\tiny[0.74, 300]}\\
\cfg{\Kout}{0.5}, unit weights & 2.74$\uparrow$ {\tiny[1.65, 3.41]} & 1.00 {\tiny[0.82, 1.08]} & 1.37$\uparrow$ {\tiny[1.05, 2.00]} & 1.53 {\tiny[0.49, 3.91]} & 1.99$\uparrow$ {\tiny[1.76, 2.69]} & 3.05$\uparrow$ {\tiny[1.99, 190]}\\
\cfg{\Kout}{\rho}, independent scramble & 0.99 {\tiny[0.88, 1.20]} & 1.01 {\tiny[0.99, 1.03]} & 1.01 {\tiny[0.56, 1.14]} & 1.05 {\tiny[0.61, 2.26]} & 1.17 {\tiny[0.72, 1.48]} & 1.08 {\tiny[0.80, 210]}\\
\addlinespace
\multicolumn{7}{@{}l}{\emph{D.\ \cfg{\Kout}{\rho} rebuilt during the QN phase (Table~\ref{tab:redraw}); reference: the fixed set of \cfg{\Kout}{\rho}}}\\
rebuilt every 500, memory kept & 1.08 {\tiny[0.87, 1.72]} 2/6 & 1.01 {\tiny[0.97, 1.05]} 2/6 & 1.36 {\tiny[0.95, 1.63]} 1/6 & 1.70 {\tiny[0.66, 2.55]} 1/6 & 1.58 {\tiny[0.90, 1.79]} 1/6 & 2.58$\uparrow$ {\tiny[2.08, 3.95]} 0/6\\
rebuilt every 500, PD & 5.73$\uparrow$ {\tiny[5.40, 7.10]} 0/6 & 1.11 {\tiny[1.00, 1.37]} 1/6 & 1.36 {\tiny[0.95, 1.63]} 1/6 & 1.70 {\tiny[0.66, 2.55]} 1/6 & 1.58 {\tiny[0.90, 1.79]} 1/6 & 2.58$\uparrow$ {\tiny[2.08, 3.95]} 0/6\\
\begin{tabular}[t]{@{}l@{}}rescrambled every 500,\\rebuilt every 10{,}000\end{tabular} & 0.99 {\tiny[0.91, 1.19]} 3/6 & 1.01 {\tiny[0.98, 1.02]} 2/6 & 1.31 {\tiny[0.94, 1.86]} 1/6 & 1.44 {\tiny[0.69, 2.66]} 2/6 & 1.64$\uparrow$ {\tiny[1.30, 2.84]} 0/6 & 3.01$\uparrow$ {\tiny[2.26, 4.78]} 0/6\\
\bottomrule
\end{tabular}}
\end{table}

\begin{table}[!htbp]
\centering
\caption{Memory rule on Burgers and AC, $n=16{,}384$: median paired ratio of the error under the PD rule to that with the memory kept (ratio), interval of \ref{app:stats}, number $k$ of seeds with the higher error under the PD rule, and smallest and largest number of resets of the curvature memory per run, of 79 positive-definiteness tests per run (vRBA-100: 399); ten seeds for the redraws, six for the rebuilt set of \cfg{\Kout}{\rho}.}
\label{tab:app-memrule}
\footnotesize
\begin{tabular}{@{}l*{2}{r@{\hspace{3pt}}l@{\hspace{3pt}}r@{\hspace{6pt}}c}@{}}
\toprule
 & \multicolumn{4}{c}{Burgers} & \multicolumn{4}{c}{AC}\\
\cmidrule(lr){2-5}\cmidrule(l){6-9}
\textbf{Redraw} & ratio & interval & $k$ & resets & ratio & interval & $k$ & resets\\
\midrule
Uniform, every 500 & $1.59$ & {\scriptsize$[0.70,\,4.97]$} & $6$ & $2$--$3$ & $1.04$ & {\scriptsize$[0.56,\,2.15]$} & $5$ & $1$--$3$\\
RAD, every 500 & $5.59$ & {\scriptsize$[4.08,\,8.37]$} & $10$ & $4$--$5$ & $1.19$ & {\scriptsize$[1.10,\,1.62]$} & $10$ & $2$--$4$\\
vRBA, every 100 & $4.05$ & {\scriptsize$[2.27,\,7.87]$} & $10$ & $3$--$4$ & $1.46$ & {\scriptsize$[1.29,\,1.73]$} & $10$ & $2$--$4$\\
\cfg{\Kout}{\rho}, rebuilt every 500 & $5.95$ & {\scriptsize$[3.14,\,6.73]$} & $6$ & $6$--$7$ & $1.11$ & {\scriptsize$[1.00,\,1.36]$} & $5$ & $3$--$7$\\
\bottomrule
\end{tabular}~
\end{table}

\FloatBarrier

\subsection{Collocation sets of the fixed rules}\label{app:res-sets}
\begin{figure}[!htbp]
\centering
\includegraphics[width=\linewidth]{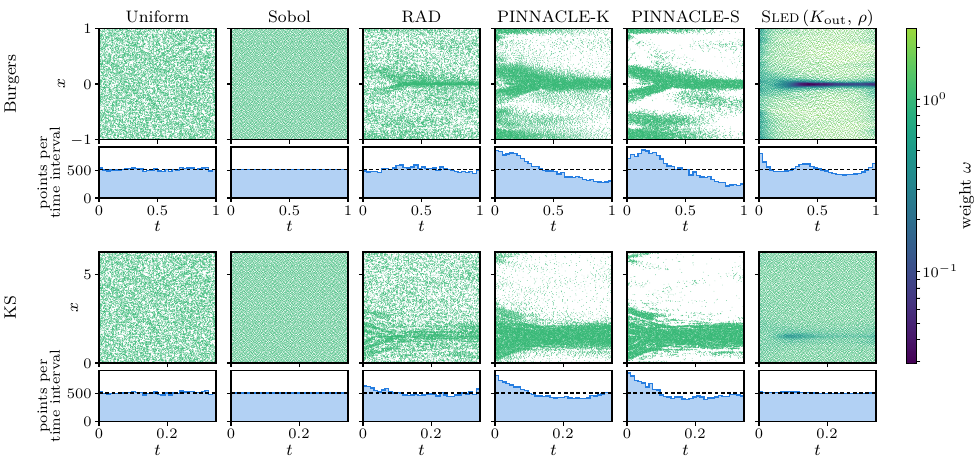}
\caption{Collocation sets of the fixed rules of Table~\ref{tab:study-protocols} at the pre-trained parameters of one seed, $n=16{,}384$, on Burgers (top) and KS (bottom), colored by $\omega$ on one log scale; every rule except \sled{} has unit weights. Under each set, points per time interval ($32$ equal-length intervals), with the uniform-set count $n/32$ as a dashed line.}\label{fig:rule-sets}
\end{figure}

Fig.~\ref{fig:rule-sets} shows the sets of the fixed rules on Burgers and KS.
On Burgers, every rule except the uniform set and the Sobol points places more points near the shock layer, and PINNACLE-K and PINNACLE-S also place more points early than late in time.

\FloatBarrier

\subsection{Pointwise error and error during the QN phase}\label{app:res-gl}
\begin{figure}[!htbp]
\centering
\includegraphics[width=\linewidth]{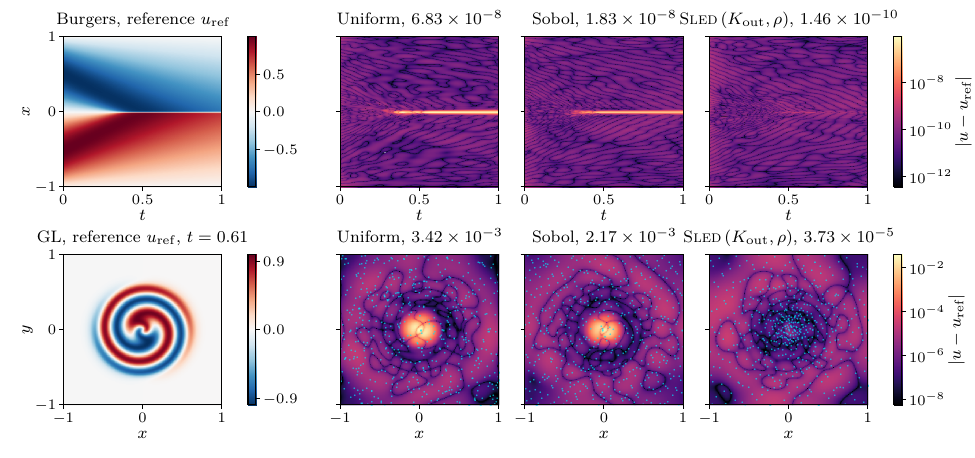}
\caption{Pointwise error at the end of the QN phase. $|u-u_{\mathrm{ref}}|$ for Uniform, Sobol and \cfg{\Kout}{\rho} on Burgers (top) and GL (bottom), one seed, $n=16{,}384$, with the reference solution on the left (GL: $u_{\mathrm{ref}}$ at one time slice); one log color scale per row; the relative $L^2$ error of the seed in the panel titles. GL: the points of each set in the time interval around the slice ($1/32$ of the time range).}\label{fig:fields}
\end{figure}

Fig.~\ref{fig:fields} shows the pointwise error of one seed on Burgers and GL.
On Burgers, the pointwise error of the fixed uniform set and of the Sobol points concentrates along the shock layer, whereas that of \cfg{\Kout}{\rho} does not: its largest values lie away from the shock layer, and its maximum is far below theirs.
On GL, the pointwise error of the fixed uniform set and of the Sobol points concentrates near the origin, where the points of \cfg{\Kout}{\rho} cluster.

\begin{figure}[!htbp]
\centering
\includegraphics[width=\linewidth]{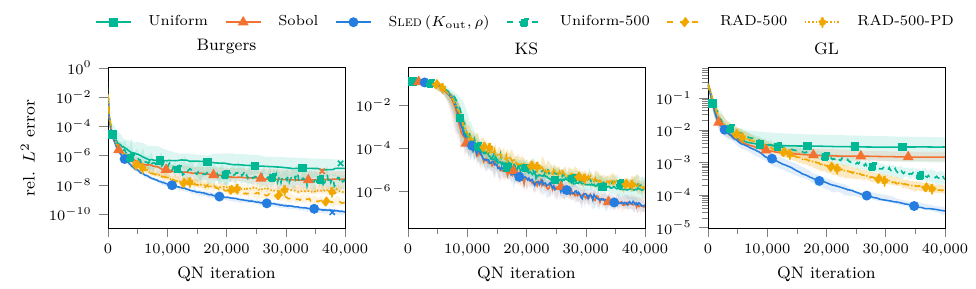}
\caption{Error during the QN phase. Relative $L^2$ error against the QN iteration for Uniform, Sobol, \cfg{\Kout}{\rho}, Uniform-500, RAD-500 and RAD-500-PD (redrawn every 500 iterations), on Burgers, KS and GL, $n=16{,}384$; median over ten seeds with the range as a band. Fixed sets: solid; redrawn sets: dashed (memory kept) or dotted (PD). Crosses, in the color of the protocol: runs that ended before 40{,}000 iterations.}\label{fig:histories}
\end{figure}

\FloatBarrier
Fig.~\ref{fig:histories} shows the error against the QN iteration on Burgers, KS and GL.
On Burgers and GL, the errors of the fixed uniform set and of the Sobol points level off, whereas that of \cfg{\Kout}{\rho} still decreases at the end of the QN phase.
On KS, the Sobol points and \cfg{\Kout}{\rho} end close together, below the other protocols of the figure.

\FloatBarrier

\section{Settings, reference solutions and statistics}\label{app:setup}

\subsection{EvalCard of the main comparison}\label{app:evalcard}
Fig.~\ref{fig:evalcard-card} gives the EvalCard; Table~\ref{tab:settings} gives the benchmark-specific settings.

\begin{figure}[htbp]
\setlength{\fboxsep}{6pt}\setlength{\fboxrule}{0.8pt}
\fbox{\begin{minipage}{\dimexpr\linewidth-2\fboxsep-2\fboxrule\relax}
{\large\textbf{EvalCard: Domain-Importance Adaptation in the QN Phase}}\par
\vspace{0.3em}\hrule\vspace{0.4em}
\small
\vspace{0.4em}
\noindent\looseness=-1\textbf{Claim under Evaluation.}
In the QN phase of two-phase training, the domain-importance adaptation protocol, i.e., the rule, the schedule and the memory rule of the collocation set, strongly affects the relative $L^2$ error, and a fixed set of \cfg{\Kout}{\rho}, built once from the pre-trained parameters, is competitive with every protocol implemented from the literature on every benchmark.
Tested on six time-dependent benchmarks: four 1D equations (Burgers, AC, KdV, KS) and two 2D equations (GL, RT).

\vspace{0.5em}
\noindent\textbf{Surrounding Pipeline.} The fixed components of the best results of PINNeval.\par\vspace{0.3ex}
{\centering\footnotesize
\begin{tabular}{@{}l>{\raggedright\arraybackslash}p{0.56\linewidth}l@{}}
\toprule
Component & Choice & Hyperparameters\\
\midrule
Architecture & MLP, $5$ hidden layers of width $64$, random Fourier features & Table~\ref{tab:settings}\\
Loss balancing & from the gradient norms every $1{,}000$ iterations in pre-training, fixed in the QN phase & Table~\ref{tab:settings}\\
Pre-training & SOAP, 2{,}000 iterations (20{,}000 on GL and RT), 8{,}192 points redrawn at every iteration (uniform; Langevin on RT) & Table~\ref{tab:settings}\\
QN phase & SSBroyden, float64, at most 40{,}000 iterations & Table~\ref{tab:settings}, \ref{sec:ssbroyden}\\
\bottomrule
\end{tabular}\par}

\vspace{0.5em}
\noindent\textbf{Domain-Importance Adaptation (QN phase).}\par\vspace{0.3ex}
{\centering\footnotesize
\begin{tabular}{@{}l>{\raggedright\arraybackslash}p{0.26\linewidth}>{\raggedright\arraybackslash}p{0.24\linewidth}>{\raggedright\arraybackslash}p{0.24\linewidth}@{}}
\toprule
Setting & Fixed sets & Redrawn & \sled{}\\
\midrule
Protocols & Sobol, Uniform, RAD, PINNACLE-K, PINNACLE-S & Uniform-500-PD, RAD-500-PD, vRBA-100-PD & \cfg{\Kout}{\rho}, \cfg{\Kout}{0.75}, \cfg{\Kfeat}{0.75}\\
Set size & \multicolumn{3}{l}{$n=16{,}384$ for every protocol}\\
Update frequency & -- & every 500 (vRBA: 100) & --\\
Memory rule & -- & PD rule (kept: Table~\ref{tab:redraw}) & --\\
Hyperparameters & \ref{app:protocols} & \ref{app:protocols} & Algorithm~\ref{alg:sled}, \ref{app:sled}\\
\bottomrule
\end{tabular}\par}

\vspace{0.5em}
\noindent\textbf{Evaluation Conditions.}
Float64 precision; run times on one NVIDIA A100 GPU with 80\,GB of VRAM; ten seeds, the same for every protocol, each protocol starting from the pre-trained parameters of its benchmark and seed.
Reported: the median over the seeds of the relative $L^2$ error at the end of the QN phase (GL: real part $u$ of $A$; RT: temperature $T$), the failed seeds, the time to construct the set and the time per QN iteration.
Bold: a median without a failed seed within a factor of 1.3 of the lowest median of its column, as a visual aid; every protocol is paired with \cfg{\Kout}{\rho} seed by seed (\ref{app:stats}).

\vspace{0.5em}
\noindent\textbf{Results.}
Median errors: Table~\ref{tab:main-results}; every seed: Fig.~\ref{fig:perseed}; paired comparisons: Table~\ref{tab:app-ratios}; redraw study: Table~\ref{tab:redraw}; construction time: Section~\ref{sec:res-size}; time per iteration: Table~\ref{tab:app-runtime-n}; memory rule: Table~\ref{tab:app-memrule}.
\end{minipage}}
\caption{EvalCard of the main comparison (Section~\ref{sec:res-protocols}), in the format of PINNeval~\citep{pinneval2026}.}
\label{fig:evalcard-card}
\end{figure}

\subsection{Reference solutions and realized horizons}\label{app:references}
On KS and GL, the realized horizon ends at the last stored time of the data of \citet{wang2026pseudo} within their time range: $t\in[0,0.344]$ instead of $[0,0.35]$ on KS and $t\in[0,0.79]$ instead of $[0,0.8]$ on GL.
The RT benchmark is solved on the window $t\in[1.01,5.76]$ of its reference trajectory (Table~\ref{tab:references}), shifted to start at $0$.
The self-convergence in Table~\ref{tab:references} is the relative $L^2$ distance of the reference solution to a solve at twice the resolution and half the time step; on RT, it is the distance to an independent second solver at the same resolution.

\begin{table}[htbp]
\centering
\caption{Reference solutions, computed in double precision: solver, resolution, time step and self-convergence.}
\label{tab:references}
\resizebox{\linewidth}{!}{
\begin{tabular}{@{}lllll@{}}
\toprule
\textbf{Benchmark} & \textbf{Solver} & \textbf{Resolution} & $\boldsymbol{\Delta t}$ & \textbf{Self-convergence} \\
\midrule
Burgers & Fourier ETDRK4~\citep{cox2002exponential,kassam2005fourth} & $2{,}044$ modes & $2.5\times10^{-6}$ & $1.9\times10^{-11}$ \\
AC & Fourier ETDRK4 & $8{,}176$ modes & $10^{-5}$ & $5.9\times10^{-11}$ \\
KdV & Chebfun \texttt{spin} & $511$ modes on $[-1,1]$ & $10^{-5}$ & $5.5\times10^{-12}$ \\
KS & Chebfun \texttt{spin} & $511$ modes on $[0,2\pi]$ & $10^{-5}$ & $3.0\times10^{-9}$ \\
GL & Chebfun \texttt{spin2}~\citep{montanelli2020solving} & $200\times200$ on $[-1,1]^2$ & $10^{-3}$ & $3.2\times10^{-8}$ \\
RT & Fourier--Chebyshev IMEX SBDF3~\citep{ascher1995implicit} & $384\times512$ on $[0,1]\times[0,2]$ & $1.5625\times10^{-4}$ & $6.3\times10^{-9}$ \\
\bottomrule
\end{tabular}
}
\end{table}

\subsection{Settings of the pipeline}\label{app:settings}
The settings of Table~\ref{tab:settings} are the same for every protocol.
The random Fourier feature embedding has dimension $64$, and its scale is the initial standard deviation of a trainable kernel.
Periodicity is imposed by the embedding $[\cos\beta x,\sin\beta x]$, with the frequency $\beta$, on the axes listed in Table~\ref{tab:settings}.
The learning rate of pre-training rises linearly and then decays exponentially, so the decay does not start on the four benchmarks with $2{,}000$ pre-training iterations.
The constants of \sled{} are the same on every benchmark, and their values are in Algorithms~\ref{alg:sled} and~\ref{alg:nystrom} and in \ref{app:sled}.
The released code uses JAX~0.12.0.1~\citep{bradbury2018jax} with CUDA~13.0.
Parts of the code of this study were written with Claude (Anthropic) and reviewed and tested by the author.

\begin{table}[htbp]
\centering
\caption{Settings per benchmark and relative $L^2$ error of the pre-trained network over the ten seeds.}
\label{tab:settings}
\resizebox{\linewidth}{!}{
\begin{tabular}{lcccccc}
\toprule
 & \textbf{Burgers} & \textbf{AC} & \textbf{KdV} & \textbf{KS} & \textbf{GL} & \textbf{RT}\\
\midrule
\multicolumn{7}{@{}l}{\emph{Network (MLP, $5$ hidden layers of width $64$)}}\\
Activation & tanh & tanh & tanh & tanh & swish~\citep{ramachandran2017searching} & swish\\
Fourier feature scale & $1.0$ & $1.0$ & $1.0$ & $2.0$ & $1.0$ & $1.0$\\
Outputs & $1$ & $1$ & $1$ & $1$ & $2$ & $4$\\
Parameters & $20{,}960$ & $20{,}960$ & $20{,}960$ & $20{,}961$ & $21{,}088$ & $21{,}188$\\
Physics-informed last-layer initialization~\citep{wang2024piratenets} & yes & yes & yes & no & yes & no\\
Periodic axes & $x$ & $x$ & $x$ & $x$ & $(x,y)$ & $x$\\
Frequency $\beta$ of the periodic embedding & $\pi$ & $\pi$ & $\pi$ & $1$ & $(\pi,\pi)$ & $2\pi$\\
Rescaled time input & no & no & no & yes & yes & yes\\
\midrule
\multicolumn{7}{@{}l}{\emph{Pre-training (SOAP)}}\\
Iterations & $2{,}000$ & $2{,}000$ & $2{,}000$ & $2{,}000$ & $20{,}000$ & $20{,}000$\\
Sampler of the points & uniform & uniform & uniform & uniform & uniform & Langevin \citep{jeong2025mitigating}\\
Initial learning rate & \multicolumn{6}{c}{$3\times10^{-3}$} \\
Decay rate; decay steps & \multicolumn{6}{c}{$0.9$; $2{,}000$} \\
Learning-rate ramp steps & \multicolumn{6}{c}{$2{,}000$} \\
SOAP $\beta_1$, $\beta_2$; stabilization constant & \multicolumn{6}{c}{$0.95$, $0.95$; $10^{-8}$} \\
Loss weights & \multicolumn{6}{c}{gradient norms every $1{,}000$ iterations (momentum $0.9$), then fixed} \\
\midrule
\multicolumn{7}{@{}l}{\emph{QN phase (SSBroyden, float64)}}\\
Line search & \multicolumn{6}{c}{strong Wolfe conditions, $c_1=10^{-4}$, $c_2=0.9$} \\
Early end & \multicolumn{6}{c}{after three iterations in a row without a decrease of the loss} \\
\midrule
\multicolumn{7}{@{}l}{\emph{Loss}}\\
Initial-condition grid (reference grid) & $512$ & $512$ & $512$ & $512$ & $200\times200$ & $100\times200$\\
Boundary term & \multicolumn{5}{c}{none (periodicity in the network)} & walls $y\in\{0,2\}$ \\
Initial weight, residual & \multicolumn{6}{c}{$1$} \\
Initial weight, initial condition & $1$ & $1$ & $10$ & $1{,}000$ & $100$ (both fields) & $100$ ($u,v$), $10$ ($T$)\\
Initial weight, walls & \multicolumn{5}{c}{---} & $100$ ($u,v$), $10$ ($T$) \\
\midrule
\multicolumn{7}{@{}l}{\emph{Error of the pre-trained network}}\\
Median & $1.4\times10^{-2}$ & $6.7\times10^{-2}$ & $3.5\times10^{-1}$ & $1.3\times10^{-1}$ & $2.5\times10^{-1}$ & $2.2\times10^{-1}$\\
Smallest & $8.7\times10^{-3}$ & $5.5\times10^{-2}$ & $2.7\times10^{-1}$ & $1.3\times10^{-1}$ & $1.9\times10^{-1}$ & $2.0\times10^{-1}$\\
Largest & $1.2\times10^{-1}$ & $9.4\times10^{-2}$ & $4.6\times10^{-1}$ & $1.3\times10^{-1}$ & $3.3\times10^{-1}$ & $2.5\times10^{-1}$\\
\bottomrule
\end{tabular}
}
\end{table}

\subsection{The choice of SSBroyden and the positive-definiteness test}\label{sec:ssbroyden}
In \citet{kiyani2025optimizer}, SSBroyden reached a lower relative $L^2$ error than L-BFGS and BFGS on the viscous Burgers equation, and in \citet{urban2025unveiling} a lower error than BFGS on Grad--Shafranov problems.
At every redraw or rebuild under the PD rule, $H$ is replaced by its symmetric part $\tfrac12(H+H^\top)$, which is kept if its Cholesky factorization exists and reset to $I$ otherwise.

\subsection{Seeds and paired comparisons}\label{app:stats}
The main comparison and the redraw study, except its rebuilt sets of \cfg{\Kout}{\rho}, use the ten seeds 2, 3, 5, 7, 11, 13, 17, 19, 23, 27; so do the configurations \cfg{\Kout}{0.75} and \cfg{\Kfeat}{0.75} of Table~\ref{tab:configs} and the Sobol points, the share~$1$ of block~B.
Every other configuration and the set-size study (Section~\ref{sec:res-size}) use the first six of these seeds.
In Tables~\ref{tab:main-results} and~\ref{tab:app-size}, a median without a failed seed is bold if it is within a factor of 1.3 of the lowest median of its column (Table~\ref{tab:app-size}: of its benchmark and set size); the bold marks are a visual aid that compares medians, not the outcome of a test.

Since every run of a seed starts from the pre-trained parameters of that seed, errors are paired by seed.
For each paired comparison (Tables~\ref{tab:configs}, \ref{tab:app-ratios}, \ref{tab:configs-full} and~\ref{tab:app-memrule}), we report the median over the seeds of the ratio of the error to that of the reference run on the same seed, the number of seeds on which one of the two runs has the lower error (the caption says which run) and, in Tables~\ref{tab:app-ratios}, \ref{tab:configs-full} and~\ref{tab:app-memrule}, an interval for the median ratio, from the second smallest to the second largest ratio at ten seeds and from the smallest to the largest at six.
For independent seeds, this interval is a confidence interval with coverage at least 0.97 at ten seeds and at least 0.968 at six.
In Tables~\ref{tab:configs} and~\ref{tab:configs-full}, the mark $\downarrow$ requires the upper of the two middle ratios (the sixth smallest of ten, or the fourth of six) to be at most $1/1.3$, and $\uparrow$ requires the lower of the two middle ratios (the fifth of ten, or the third of six) to be at least $1.3$.
In the text, two runs are called within a factor of~2 when the interval for their median ratio lies in $[1/2,2]$ without a $\downarrow$ or $\uparrow$ mark; when the interval extends beyond $[1/2,2]$ without a mark, the seeds do not resolve the difference.

\section{Settings of the protocols implemented from the literature}\label{app:protocols}

\begin{table}[!t]
\centering
\footnotesize
\setlength{\tabcolsep}{3pt}
\renewcommand{\arraystretch}{1.1}
\caption{Sources of the protocols implemented from the literature and how they treat the collocation set.}
\label{tab:protocols}
\begin{tabular}{@{}L{102pt}L{72pt}L{74pt}L{100pt}L{82pt}@{}}
\toprule
Source & Optimizer & Rule & Schedule & Memory rule \\
\midrule
\citet{wu2023comprehensive}, fixed baselines & L-BFGS & uniform; Sobol points & drawn once & --- \\
\citet{wu2023comprehensive} & L-BFGS & RAD & between blocks of Adam and L-BFGS & new per block (code) \\
\citet{urban2025unveiling} & BFGS, SSBFGS, SSBroyden & uniform & every 500 iterations & not stated \\
\citet{kiyani2025optimizer} & SSBroyden & RAD & every 500 iterations (KS) & PD rule (code) \\
\citet{toscano2026vrba} & SSBroyden & vRBA weights, fixed candidate points (code) & every 100 iterations & PD rule (code) \\
\citet{lau2024pinnacle} & Adam only & PINNACLE & on a drift of the tangent kernel & --- \\
\bottomrule
\end{tabular}
\par\smallskip\footnotesize
SSBFGS: self-scaled BFGS. (code): read from the released code, not stated in the paper.
\end{table}

The fixed uniform set and the fixed Sobol points follow the fixed baselines of \citet{wu2023comprehensive} and are drawn once for the QN phase; our Sobol points are scrambled, whereas the released code of \citet{wu2023comprehensive} uses Sobol points without scrambling and without their first points.
For Uniform-500-PD, we follow \citet{urban2025unveiling} and redraw $n$ i.i.d.\ uniform points every 500 QN iterations; since the source does not state a memory rule, the protocol uses the PD rule of the released codes of \citet{kiyani2025optimizer} and \citet{toscano2026vrba}.
For vRBA-100-PD and its variant vRBA-100 with the memory kept, we follow the SSBroyden phase of the released code of \citet{toscano2026vrba}.
A set of $8n=2^{17}$ Latin hypercube candidate points is drawn once after pre-training, and each candidate point has a weight $\chi$, initially $1$.
At the $j$-th redraw, the weights are updated on all candidate points at the current parameters,
\begin{equation*}
\chi\leftarrow 0.1\,\chi+0.9\,(j+2)^{r/r_{\max}-1},
\end{equation*}
where $r$ is the residual magnitude (Section~\ref{sec:sled-score}) of a candidate point and $r_{\max}$ its maximum over the candidate points.
The $n$ points are then drawn without replacement with probability proportional to $\chi$, and they enter the loss with unit weights.
Our version differs from the source in three ways: (1) there are $8n$ candidate points instead of $2\times10^5$; (2) with several residuals, $r$ is the residual magnitude above, which is also the score of RAD, whereas the source treats one equation; and (3) the update is that of the released code, in closed form, with its constants, not those given by \citet[Table~6]{toscano2026vrba}.
Our RAD protocols draw the $n$ points without replacement from $8n=2^{17}$ uniform candidate points, as the released codes of \citet{wu2023comprehensive} and \citet{kiyani2025optimizer} do from larger pools.
On every benchmark, the RAD redraws use the period that \citet{kiyani2025optimizer} use on KS, 500 QN iterations.
The density of RAD is proportional to $\lvert r\rvert/\overline{\lvert r\rvert}+1$, where the bar denotes the mean over the candidate points (exponent and constant one, as in \citet{wu2023comprehensive} and in the redraws of \citet{kiyani2025optimizer}), i.e., the density of Eq.~\eqref{eq:density} with the score $\lvert r\rvert$ and the share 0.5.
For PINNACLE-K and PINNACLE-S, we follow the released code of \citet{lau2024pinnacle}, which trains with Adam only and redraws its set on a drift of the tangent kernel; we apply its selection rule once, to the pre-trained parameters, or, for PINNACLE-K-500, every 500 QN iterations, to the current parameters.
Each of the $4n$ uniform candidate points is embedded by the empirical tangent kernel of the stacked residual at the parameters of the selection, using every eigenpair of the kernel matrix of the reference points whose eigenvalue exceeds $10^{-10}$ times the largest, scaled by the inverse square root of the eigenvalue as in the released code.
PINNACLE-K selects $n$ distinct candidate points by $k$-means++ seeding on these embeddings, and PINNACLE-S draws $n$ candidate points without replacement with probability proportional to the squared norm of the embedding; both sets enter the loss with unit weights, as in the source.
Our version differs from the released code in two ways: the reference points are the $L=1{,}024$ landmarks of \ref{app:nystrom} instead of the current training set, and the eigenvalue cut is relative and in double precision instead of the absolute cut $10^{-8}$ in single precision.

\section*{CRediT authorship contribution statement}
\textbf{Kevin von Bargen:} Conceptualization, Methodology, Software, Validation, Formal analysis, Investigation, Data curation, Writing -- original draft, Writing -- review \& editing, Visualization.

\section*{Declaration of competing interest}
The author declares no known competing financial interests or personal relationships that could have appeared to influence the work reported in this paper.

\section*{Data availability}
The repository \mbox{\url{https://github.com/KevinvonBargen/SLED}} holds the code and the pre-trained parameters of this study.

\section*{Acknowledgments}
This research was supported by the Lower Saxony Ministry of Science and Culture (MWK), funded through the zukunft.niedersachsen program of the Volkswagen Foundation, Germany (ZN4072).
The computations were carried out on the high-performance computing cluster of Osnabr\"uck University, funded by the Deutsche Forschungsgemeinschaft (DFG, German Research Foundation), project number 456666331.

\section*{Declaration of generative AI and AI-assisted technologies in the manuscript preparation process}
During the preparation of this work the author used Claude (Anthropic) to assist with proofs, which the author verified line by line; to write verification scripts and parts of the experiment code, which the author reviewed and tested; for literature search and to check bibliographic entries; and to draft and revise text, including the presentation of this manuscript, from the author's text and results.
Generative AI was not used to generate synthetic data or to clean data.
All experiments were designed and run by the author.
After using this tool/service, the author reviewed and edited the content as needed and takes full responsibility for the content of the publication.

\bibliographystyle{elsarticle-num-names}
\bibliography{refs}

\end{document}